\pdfoutput=1
\documentclass[5p,twocolumn]{elsarticle}

\usepackage{amsmath,amssymb}
\usepackage{booktabs}
\usepackage{array}
\usepackage{graphicx}
\usepackage{subcaption}
\usepackage{siunitx}
\usepackage{microtype}
\usepackage{xcolor}
\usepackage{tikz}
\usetikzlibrary{positioning,arrows.meta,calc}
\usepackage{fontawesome5}
\definecolor{cSlate}{HTML}{34495E}\definecolor{cBlue}{HTML}{0072B2}\definecolor{cRed}{HTML}{D55E00}
\definecolor{cOrange}{HTML}{E69F00}\definecolor{cGrayBlue}{HTML}{CCD7E1}\definecolor{cPale}{HTML}{EAF0F4}
\usepackage[hidelinks]{hyperref}
\usepackage[capitalize,noabbrev]{cleveref}
\graphicspath{{figures/}}

\newcommand{\NumClips}{13{,}532}
\newcommand{\NumVideos}{2{,}869}
\newcommand{\NumChannels}{881}
\newcommand{\NumHours}{11.0}
\newcommand{\ClipDurMin}{1.5}
\newcommand{\ClipDurMax}{5.0}
\newcommand{\ClipDurMedian}{2.92}
\newcommand{\NumClasses}{7}
\newcommand{\NumHappy}{3{,}276}
\newcommand{\PctHappy}{24.2}
\newcommand{\NumSad}{1{,}327}
\newcommand{\NumNeutral}{6{,}428}
\newcommand{\PctNeutral}{47.5}
\newcommand{\NumAngry}{1{,}428}
\newcommand{\NumSurprise}{578}
\newcommand{\PctSurprise}{4.3}
\newcommand{\NumDisgust}{284}
\newcommand{\PctDisgust}{2.1}
\newcommand{\NumFear}{211}
\newcommand{\PctFear}{1.6}
\newcommand{\PctFilmSadAngryFearMin}{85.1}  %
\newcommand{\PctFilmSadAngryFearMax}{88.7}
\newcommand{\NumFilmTv}{8{,}548}
\newcommand{\PctFilmTv}{63.2}
\newcommand{\NumVideosFilmTv}{1{,}165}
\newcommand{\NumChannelsFilmTv}{23}
\newcommand{\NumVlog}{2{,}944}
\newcommand{\PctVlog}{21.8}
\newcommand{\NumVideosVlog}{1{,}167}
\newcommand{\NumChannelsVlog}{775}
\newcommand{\NumTalk}{1{,}838}
\newcommand{\PctTalk}{13.6}
\newcommand{\NumVideosTalk}{404}
\newcommand{\NumChannelsTalk}{5}
\newcommand{\NumShorts}{202}
\newcommand{\PctShorts}{1.5}
\newcommand{\NumVideosShorts}{133}
\newcommand{\NumChannelsShorts}{107}
\newcommand{\NumSourceGroups}{17}
\newcommand{\ClipsPerVideoMedian}{5}
\newcommand{\ClipsPerVideoMax}{10}
\newcommand{\TopChannelPct}{14.2}
\newcommand{\TopThreeChannelsPct}{35.1}
\newcommand{\NumPeakClips}{9{,}435}
\newcommand{\NumRandomClips}{4{,}097}
\newcommand{\PctShortSideSevenTwenty}{99.0}  %
\newcommand{\FpsMedian}{25}

\newcommand{\ScanRes}{360}
\newcommand{\FetchRes}{720}
\newcommand{\ScanFps}{4}
\newcommand{\SceneThreshold}{27}
\newcommand{\MinFaceSide}{80}
\newcommand{\MinFaceCoverage}{80}
\newcommand{\FaceDominance}{3}
\newcommand{\MinDominanceRatio}{90}
\newcommand{\MinSpeechRatio}{30}
\newcommand{\MinClipLen}{1.5}
\newcommand{\PeakLenMin}{3}
\newcommand{\PeakLenMax}{5}
\newcommand{\RandomLenMin}{2}
\newcommand{\RandomLenMax}{5}
\newcommand{\PeakFraction}{70}
\newcommand{\MinGapS}{5}
\newcommand{\MinFps}{20}
\newcommand{\LlmFrames}{8}
\newcommand{\FaceSize}{256}
\newcommand{\JpegQuality}{95}
\newcommand{\AudioRateKHz}{44.1}
\newcommand{\EpisodesPerSeries}{3}
\newcommand{\MaxClipsPerVideoFilm}{12}
\newcommand{\MaxClipsPerVideoOther}{8}
\newcommand{\NumFolds}{5}
\newcommand{\Seed}{42}
\newcommand{\MinAge}{18}  %

\newcommand{\NumCut}{20{,}722}  %
\newcommand{\NumFaceOk}{16{,}040}
\newcommand{\NumLabelled}{15{,}969}
\newcommand{\NumDropForeign}{794}
\newcommand{\NumDropMinor}{770}
\newcommand{\NumDropNotLive}{721}
\newcommand{\NumDropReupload}{86}
\newcommand{\NumDropFaceCheck}{31}
\newcommand{\NumDropHuman}{15}
\newcommand{\NumDropTotal}{2{,}437}
\newcommand{\NumDropOccluded}{3}
\newcommand{\NumDropDupFootage}{17}
\newcommand{\NumDropDupCrossFold}{8}
\newcommand{\DupCosThreshold}{0.95}  %
\newcommand{\ScreenPrecision}{0.81}  %
\newcommand{\ScreenRecall}{64}
\newcommand{\ScreenResidualN}{6}  %
\newcommand{\ScreenResidualOf}{159}
\newcommand{\ScreenResidualPct}{3.8}

\newcommand{\NumDevGold}{150}
\newcommand{\NumDevMajority}{94}
\newcommand{\KappaDev}{0.60}
\newcommand{\NumDevAllThree}{85}
\newcommand{\NumTestGold}{350}
\newcommand{\NumTestMajority}{267}
\newcommand{\KappaTest}{0.55}
\newcommand{\NumTestAllThree}{269}
\newcommand{\CohenTestMin}{0.51}
\newcommand{\CohenTestMax}{0.65}
\newcommand{\NumTestRandom}{175}
\newcommand{\NumTestEnrichPerClass}{35}
\newcommand{\NumTestInRelease}{254}
\newcommand{\NumTestRandomInRelease}{130}
\newcommand{\NumHumanAnnotators}{3}
\newcommand{\NumEnrichClasses}{5}
\newcommand{\LlmFrameSide}{512}  %
\newcommand{\NumMachineAnnotators}{5}
\newcommand{\NumLlmAnnotators}{2}
\newcommand{\NumOpenAnnotators}{3}
\newcommand{\HumanVsPairMin}{71.7}
\newcommand{\HumanVsPairMax}{84.6}

\newcommand{\AccGpt}{72.0}
\newcommand{\FOneGpt}{64.2}
\newcommand{\UarGpt}{61.0}
\newcommand{\AccSonnet}{70.1}
\newcommand{\FOneSonnet}{56.4}
\newcommand{\UarSonnet}{55.6}
\newcommand{\AccHse}{42.1}
\newcommand{\FOneHse}{35.6}
\newcommand{\UarHse}{43.3}
\newcommand{\AccEvec}{46.5}
\newcommand{\FOneEvec}{42.9}
\newcommand{\UarEvec}{52.2}
\newcommand{\AccLibre}{27.6}
\newcommand{\FOneLibre}{18.5}
\newcommand{\UarLibre}{19.8}
\newcommand{\AccSoft}{74.0}
\newcommand{\FOneSoft}{64.0}
\newcommand{\UarSoft}{68.5}
\newcommand{\AccDs}{57.5}
\newcommand{\FOneDs}{45.7}
\newcommand{\UarDs}{48.3}
\newcommand{\AccText}{76.0}
\newcommand{\FOneText}{67.0}
\newcommand{\UarText}{68.2}
\newcommand{\NllSoft}{0.926}
\newcommand{\JsdSoft}{0.239}
\newcommand{\EceSoft}{0.058}
\newcommand{\NllDs}{1.272}
\newcommand{\JsdDs}{0.360}
\newcommand{\EceDs}{0.089}
\newcommand{\DiffFOneSoftGpt}{\ensuremath{-}0.1}
\newcommand{\DiffAccSoftText}{\ensuremath{-}2.0}
\newcommand{\FOneSoftSurprise}{50.0}
\newcommand{\FOneSoftDisgust}{47.1}
\newcommand{\FOneSoftFear}{37.5}
\newcommand{\FOneSoftCommonMin}{72.9}
\newcommand{\FOneSoftCommonMax}{85.1}
\newcommand{\TempSoft}{0.392}
\newcommand{\TauB}{0.664}  %
\newcommand{\TauPrecisionTarget}{0.80}  %
\newcommand{\PrecTierB}{90.1}
\newcommand{\NumTestTierB}{142}
\newcommand{\PrecTierC}{53.6}
\newcommand{\NumTestTierC}{112}
\newcommand{\AccRandom}{76.9}
\newcommand{\PrecTierBRandom}{93.9}
\newcommand{\NumRandomTierB}{66}
\newcommand{\PrecTierCRandom}{59.4}
\newcommand{\NumRandomTierC}{64}
\newcommand{\PctMachineAtTauT}{48.6}  %
\newcommand{\NeutralHumanRandom}{42}
\newcommand{\NeutralMachineRandom}{50}
\newcommand{\NumHumanHappyTest}{51}
\newcommand{\NumLlmNeutralOnHappy}{18}
\newcommand{\NumHumanAngryTest}{49}
\newcommand{\NumLlmNeutralOnAngry}{10}

\newcommand{\NumTierA}{327}
\newcommand{\NumTierB}{6{,}416}
\newcommand{\NumTierC}{6{,}789}
\newcommand{\PctTierC}{50.2}
\newcommand{\NumTierAB}{6{,}743}
\newcommand{\PctTierAB}{49.8}
\newcommand{\NumFearAB}{24}
\newcommand{\NumSurpriseAB}{84}
\newcommand{\NumDisgustAB}{71}
\newcommand{\NumDifficultyEasy}{241}
\newcommand{\NumDifficultyChallenging}{62}
\newcommand{\NumDifficultyDifficult}{24}

\newcommand{\FoldSizeMin}{2{,}649}
\newcommand{\FoldSizeMax}{2{,}826}
\newcommand{\FoldClassSpreadPP}{3.8}  %
\newcommand{\FearABPerFoldMin}{2}
\newcommand{\FearABPerFoldMax}{8}
\newcommand{\ValFraction}{10}  %
\newcommand{\FoldABSizeMin}{1{,}309}
\newcommand{\FoldABSizeMax}{1{,}376}

\newcommand{\NumHappyTierA}{71}
\newcommand{\NumHappyTierB}{2{,}074}
\newcommand{\NumHappyTierC}{1{,}131}
\newcommand{\NumSadTierA}{42}
\newcommand{\NumSadTierB}{310}
\newcommand{\NumSadTierC}{975}
\newcommand{\NumNeutralTierA}{109}
\newcommand{\NumNeutralTierB}{3{,}539}
\newcommand{\NumNeutralTierC}{2{,}780}
\newcommand{\NumAngryTierA}{61}
\newcommand{\NumAngryTierB}{358}
\newcommand{\NumAngryTierC}{1{,}009}
\newcommand{\NumSurpriseTierA}{20}
\newcommand{\NumSurpriseTierB}{64}
\newcommand{\NumSurpriseTierC}{494}
\newcommand{\NumDisgustTierA}{11}
\newcommand{\NumDisgustTierB}{60}
\newcommand{\NumDisgustTierC}{213}
\newcommand{\NumFearTierA}{13}
\newcommand{\NumFearTierB}{11}
\newcommand{\NumFearTierC}{187}
\newcommand{\PTopMedian}{0.66}
\newcommand{\EntropyMedian}{0.53}
\newcommand{\PctAgreeMajority}{61.5}  %
\newcommand{\PctAgreeAll}{6.5}
\newcommand{\PctLlmUncertain}{54.0}
\newcommand{\VaJsdMedian}{0.50}
\newcommand{\ClipDurMedianFilmTv}{2.96}
\newcommand{\ClipDurMedianVlog}{3.19}
\newcommand{\ClipDurMedianTalk}{2.28}
\newcommand{\ClipDurMedianShorts}{3.13}
\newcommand{\VoicedMedian}{49}  %
\newcommand{\SpeechRateMedian}{3.4}  %
\newcommand{\FacePxMedianFilmTv}{321}
\newcommand{\SharpnessMedianFilmTv}{26}
\newcommand{\FacePxMedianVlog}{234}
\newcommand{\SharpnessMedianVlog}{42}
\newcommand{\FacePxMedianTalk}{242}
\newcommand{\SharpnessMedianTalk}{40}
\newcommand{\FacePxMedianShorts}{284}
\newcommand{\SharpnessMedianShorts}{52}

\newcommand{\TextAgree}{75.1}
\newcommand{\TextAgreeTierB}{91.9}
\newcommand{\TextAgreeTierC}{59.1}
\newcommand{\NumNoVoiceMeasure}{294}
\newcommand{\NumNoClearSpeech}{1{,}214}  %
\newcommand{\PctOtherVoice}{12.8}  %
\newcommand{\MinVoicedForMeasure}{10}
\newcommand{\NumVoiceMeasures}{3}
\newcommand{\NumVoiceFeatures}{88}  %
\newcommand{\ApiAudioKHz}{16}  %
\newcommand{\TextWordsMax}{3}
\newcommand{\AccVoiceOnly}{47.6}
\newcommand{\NumTextCheck}{197}
\newcommand{\NumTextCheckSelected}{200}
\newcommand{\NumTextCheckers}{3}
\newcommand{\TextOkFace}{100.0}
\newcommand{\TextAllOkFace}{89.3}
\newcommand{\TextAcOneFace}{0.93}
\newcommand{\TextFleissFace}{\ensuremath{-}0.04}
\newcommand{\TextOkVoice}{98.0}
\newcommand{\TextAllOkVoice}{70.1}
\newcommand{\TextAcOneVoice}{0.78}
\newcommand{\TextFleissVoice}{\ensuremath{-}0.05}
\newcommand{\TextOkSpeech}{91.4}
\newcommand{\TextAllOkSpeech}{54.3}
\newcommand{\TextAcOneSpeech}{0.63}
\newcommand{\TextFleissSpeech}{0.01}
\newcommand{\TextOkExplanation}{93.4}
\newcommand{\TextAllOkExplanation}{63.5}
\newcommand{\TextAcOneExplanation}{0.71}
\newcommand{\TextFleissExplanation}{\ensuremath{-}0.01}
\newcommand{\TextOkWords}{93.4}
\newcommand{\TextAllOkWords}{69.0}
\newcommand{\TextAcOneWords}{0.75}
\newcommand{\TextFleissWords}{0.03}

\newcommand{\FacePxMedian}{289}
\newcommand{\PctFaceLtOneTwelve}{3.2}
\newcommand{\YawOffsetMedian}{0.17}
\newcommand{\PctYawOffsetGtForty}{14.9}
\newcommand{\SharpnessMedian}{30}
\newcommand{\PctFaceAllFrames}{89.6}
\newcommand{\SmallFaceThreshold}{112}
\newcommand{\YawStrongThreshold}{0.40}
\newcommand{\QualityFrames}{8}  %

\newcommand{\PctSamePersonTrainSix}{40.0}
\newcommand{\CosSix}{0.6}  %
\newcommand{\PctSamePersonTrainEight}{4.3}
\newcommand{\CosEight}{0.8}  %
\newcommand{\IdentityFrames}{8}  %
\newcommand{\PctLargestPersonBlockSix}{81}  %
\newcommand{\PctLargestPersonBlockEight}{74}  %
\newcommand{\PctSamePersonTrainSixFilm}{47.4}
\newcommand{\PctSamePersonTrainSixVlog}{14.4}
\newcommand{\PctSamePersonTrainSixTalk}{49.7}

\newcommand{\BaseMmaUar}{57.95}  %
\newcommand{\BaseMmaUarSd}{1.34}  %
\newcommand{\BaseMmaWar}{77.17}  %
\newcommand{\BaseMmaWarSd}{0.92}  %
\newcommand{\BaseMmaRecHappy}{82.3}
\newcommand{\BaseMmaRecHappySd}{2.6}
\newcommand{\BaseMmaRecSad}{67.2}
\newcommand{\BaseMmaRecSadSd}{3.2}
\newcommand{\BaseMmaRecNeutral}{86.7}
\newcommand{\BaseMmaRecNeutralSd}{1.2}
\newcommand{\BaseMmaRecAngry}{58.7}
\newcommand{\BaseMmaRecAngrySd}{4.9}
\newcommand{\BaseMmaRecSurprise}{51.2}
\newcommand{\BaseMmaRecSurpriseSd}{7.3}
\newcommand{\BaseMmaRecDisgust}{34.8}
\newcommand{\BaseMmaRecDisgustSd}{9.9}
\newcommand{\BaseMmaRecFear}{24.6}
\newcommand{\BaseMmaRecFearSd}{9.2}
\newcommand{\BaseMmaUarAB}{76.05}  %
\newcommand{\BaseMmaUarABSd}{8.82}  %
\newcommand{\BaseMmaWarAB}{92.88}  %
\newcommand{\BaseMmaWarABSd}{0.77}  %
\newcommand{\BaseMmaImg}{160}  %
\newcommand{\BaseMmaLr}{$1\times10^{-4}$}
\newcommand{\BaseAbvUar}{60.13}  %
\newcommand{\BaseAbvUarSd}{2.07}  %
\newcommand{\BaseAbvWar}{77.48}  %
\newcommand{\BaseAbvWarSd}{1.28}  %
\newcommand{\BaseAbvRecHappy}{82.8}
\newcommand{\BaseAbvRecHappySd}{2.1}
\newcommand{\BaseAbvRecSad}{67.5}
\newcommand{\BaseAbvRecSadSd}{1.9}
\newcommand{\BaseAbvRecNeutral}{86.4}
\newcommand{\BaseAbvRecNeutralSd}{1.3}
\newcommand{\BaseAbvRecAngry}{57.6}
\newcommand{\BaseAbvRecAngrySd}{4.4}
\newcommand{\BaseAbvRecSurprise}{54.7}
\newcommand{\BaseAbvRecSurpriseSd}{9.1}
\newcommand{\BaseAbvRecDisgust}{39.1}
\newcommand{\BaseAbvRecDisgustSd}{10.0}
\newcommand{\BaseAbvRecFear}{32.7}
\newcommand{\BaseAbvRecFearSd}{8.1}
\newcommand{\BaseAbvUarAB}{78.22}  %
\newcommand{\BaseAbvUarABSd}{7.96}  %
\newcommand{\BaseAbvWarAB}{93.40}  %
\newcommand{\BaseAbvWarABSd}{0.67}  %
\newcommand{\BaseAbvImg}{224}  %
\newcommand{\BaseAbvLr}{$4\times10^{-5}$}
\newcommand{\BaseEpochs}{25}
\newcommand{\BaseFrames}{16}  %
\newcommand{\BaseSeed}{1}
\newcommand{\BaseAbvAboveUar}{5}  %
\newcommand{\BaseCthreeUar}{38.61}  %
\newcommand{\BaseCthreeUarSd}{0.87}  %
\newcommand{\BaseCthreeWar}{64.36}  %
\newcommand{\BaseCthreeWarSd}{0.90}  %
\newcommand{\BaseCthreeRecHappy}{69.5}
\newcommand{\BaseCthreeRecHappySd}{3.7}
\newcommand{\BaseCthreeRecSad}{37.5}
\newcommand{\BaseCthreeRecSadSd}{12.2}
\newcommand{\BaseCthreeRecNeutral}{80.0}
\newcommand{\BaseCthreeRecNeutralSd}{4.3}
\newcommand{\BaseCthreeRecAngry}{42.6}
\newcommand{\BaseCthreeRecAngrySd}{11.2}
\newcommand{\BaseCthreeRecSurprise}{30.3}
\newcommand{\BaseCthreeRecSurpriseSd}{10.8}
\newcommand{\BaseCthreeRecDisgust}{3.2}
\newcommand{\BaseCthreeRecDisgustSd}{2.6}
\newcommand{\BaseCthreeRecFear}{7.1}
\newcommand{\BaseCthreeRecFearSd}{4.3}
\newcommand{\BaseCthreeUarAB}{45.61}  %
\newcommand{\BaseCthreeUarABSd}{0.92}  %
\newcommand{\BaseCthreeWarAB}{80.31}  %
\newcommand{\BaseCthreeWarABSd}{1.47}  %
\newcommand{\BaseMaeUar}{51.78}  %
\newcommand{\BaseMaeUarSd}{0.65}  %
\newcommand{\BaseMaeWar}{74.59}  %
\newcommand{\BaseMaeWarSd}{0.82}  %
\newcommand{\BaseMaeRecHappy}{79.0}
\newcommand{\BaseMaeRecHappySd}{2.4}
\newcommand{\BaseMaeRecSad}{58.3}
\newcommand{\BaseMaeRecSadSd}{3.5}
\newcommand{\BaseMaeRecNeutral}{88.1}
\newcommand{\BaseMaeRecNeutralSd}{1.9}
\newcommand{\BaseMaeRecAngry}{51.8}
\newcommand{\BaseMaeRecAngrySd}{3.1}
\newcommand{\BaseMaeRecSurprise}{36.5}
\newcommand{\BaseMaeRecSurpriseSd}{4.8}
\newcommand{\BaseMaeRecDisgust}{30.3}
\newcommand{\BaseMaeRecDisgustSd}{2.0}
\newcommand{\BaseMaeRecFear}{18.4}
\newcommand{\BaseMaeRecFearSd}{5.8}
\newcommand{\BaseMaeUarAB}{69.55}  %
\newcommand{\BaseMaeUarABSd}{5.82}  %
\newcommand{\BaseMaeWarAB}{91.14}  %
\newcommand{\BaseMaeWarABSd}{1.06}  %
\newcommand{\BaseWavlmUar}{26.89}  %
\newcommand{\BaseWavlmUarSd}{1.85}  %
\newcommand{\BaseWavlmWar}{50.45}  %
\newcommand{\BaseWavlmWarSd}{1.51}  %
\newcommand{\BaseWavlmRecHappy}{42.3}
\newcommand{\BaseWavlmRecHappySd}{2.5}
\newcommand{\BaseWavlmRecSad}{18.8}
\newcommand{\BaseWavlmRecSadSd}{4.3}
\newcommand{\BaseWavlmRecNeutral}{72.5}
\newcommand{\BaseWavlmRecNeutralSd}{2.7}
\newcommand{\BaseWavlmRecAngry}{29.9}
\newcommand{\BaseWavlmRecAngrySd}{2.7}
\newcommand{\BaseWavlmRecSurprise}{11.9}
\newcommand{\BaseWavlmRecSurpriseSd}{2.3}
\newcommand{\BaseWavlmRecDisgust}{5.3}
\newcommand{\BaseWavlmRecDisgustSd}{2.8}
\newcommand{\BaseWavlmRecFear}{7.5}
\newcommand{\BaseWavlmRecFearSd}{5.1}
\newcommand{\BaseWavlmUarAB}{34.91}  %
\newcommand{\BaseWavlmUarABSd}{4.18}  %
\newcommand{\BaseWavlmWarAB}{62.83}  %
\newcommand{\BaseWavlmWarABSd}{1.60}  %
\newcommand{\BaseEvecUar}{27.96}  %
\newcommand{\BaseEvecUarSd}{0.75}  %
\newcommand{\BaseEvecWar}{57.12}  %
\newcommand{\BaseEvecWarSd}{0.55}  %
\newcommand{\BaseEvecUarAB}{37.61}  %
\newcommand{\BaseEvecUarABSd}{1.43}  %
\newcommand{\BaseEvecWarAB}{72.88}  %
\newcommand{\BaseEvecWarABSd}{1.12}  %
\newcommand{\BaseAmaeUar}{22.92}  %
\newcommand{\BaseAmaeUarSd}{0.81}  %
\newcommand{\BaseAmaeWar}{50.64}  %
\newcommand{\BaseAmaeWarSd}{1.86}  %
\newcommand{\BaseAmaeRecHappy}{37.0}
\newcommand{\BaseAmaeRecHappySd}{1.4}
\newcommand{\BaseAmaeRecSad}{13.9}
\newcommand{\BaseAmaeRecSadSd}{2.8}
\newcommand{\BaseAmaeRecNeutral}{78.7}
\newcommand{\BaseAmaeRecNeutralSd}{4.4}
\newcommand{\BaseAmaeRecAngry}{26.9}
\newcommand{\BaseAmaeRecAngrySd}{2.0}
\newcommand{\BaseAmaeRecSurprise}{3.1}
\newcommand{\BaseAmaeRecSurpriseSd}{2.9}
\newcommand{\BaseAmaeRecDisgust}{0.0}
\newcommand{\BaseAmaeRecDisgustSd}{0.0}
\newcommand{\BaseAmaeRecFear}{0.9}
\newcommand{\BaseAmaeRecFearSd}{1.3}
\newcommand{\BaseAmaeUarAB}{27.17}  %
\newcommand{\BaseAmaeUarABSd}{1.36}  %
\newcommand{\BaseAmaeWarAB}{61.59}  %
\newcommand{\BaseAmaeWarABSd}{2.84}  %
\newcommand{\BaseCthreeLr}{$3\times10^{-3}$}  %
\newcommand{\BaseCthreeLrMin}{$1\times10^{-4}$}
\newcommand{\BaseCthreeLrMax}{$3\times10^{-3}$}
\newcommand{\BaseCthreeLrGrid}{4}  %
\newcommand{\BaseCthreeEpochs}{40}
\newcommand{\BaseCthreeImg}{112}
\newcommand{\BaseMaeEpochs}{100}
\newcommand{\BaseMaeLr}{$3.75\times10^{-4}$}  %
\newcommand{\BaseMaeImg}{160}
\newcommand{\BaseAmaeSeconds}{5.12}  %

\newcommand{\AblVonlyUar}{57.08}  %
\newcommand{\AblVonlyUarSd}{0.76}  %
\newcommand{\AblVonlyUarAB}{75.31}  %
\newcommand{\AblVonlyUarABSd}{6.77}  %
\newcommand{\AblDiffVonlyUar}{\ensuremath{-}0.86}  %
\newcommand{\AblLossVonlyUar}{0.86}  %
\newcommand{\AblLowerVonlyUar}{4}  %
\newcommand{\AblAbtrainUar}{53.43}  %
\newcommand{\AblAbtrainUarSd}{2.17}  %
\newcommand{\AblAbtrainUarAB}{70.33}  %
\newcommand{\AblAbtrainUarABSd}{5.51}  %
\newcommand{\AblDiffAbtrainUar}{\ensuremath{-}4.52}  %
\newcommand{\AblLowerAbtrainUar}{5}  %
\newcommand{\AblMmaNoaudioUar}{50.80}  %
\newcommand{\AblMmaNoaudioUarSd}{3.72}  %
\newcommand{\AblMmaNoaudioUarAB}{68.77}  %
\newcommand{\AblMmaNoaudioUarABSd}{6.24}  %
\newcommand{\AblDiffMmaNoaudioUar}{\ensuremath{-}7.15}  %
\newcommand{\AblLossMmaNoaudioUar}{7.15}  %
\newcommand{\AblLowerMmaNoaudioUar}{5}  %
\newcommand{\AblAbvNoaudioUar}{56.52}  %
\newcommand{\AblAbvNoaudioUarSd}{2.03}  %
\newcommand{\AblAbvNoaudioUarAB}{73.95}  %
\newcommand{\AblAbvNoaudioUarABSd}{5.63}  %
\newcommand{\AblDiffAbvNoaudioUar}{\ensuremath{-}3.61}  %
\newcommand{\AblLossAbvNoaudioUar}{3.61}  %
\newcommand{\AblLowerAbvNoaudioUar}{5}  %
\newcommand{\AblMmaSoftUar}{61.24}  %
\newcommand{\AblMmaSoftUarSd}{1.35}  %
\newcommand{\AblMmaSoftUarAB}{81.89}  %
\newcommand{\AblMmaSoftUarABSd}{9.94}  %
\newcommand{\AblDiffMmaSoftUar}{3.30}  %
\newcommand{\AblLowerMmaSoftUar}{0}  %
\newcommand{\AblMmaLsUar}{57.02}  %
\newcommand{\AblMmaLsUarSd}{2.41}  %
\newcommand{\AblMmaLsUarAB}{75.07}  %
\newcommand{\AblMmaLsUarABSd}{6.53}  %
\newcommand{\AblDiffMmaLsUar}{\ensuremath{-}0.92}  %
\newcommand{\AblLowerMmaLsUar}{4}  %
\newcommand{\AblMatchabUar}{48.63}  %
\newcommand{\AblMatchabUarSd}{1.35}  %
\newcommand{\AblMatchabUarAB}{64.00}  %
\newcommand{\AblMatchabUarABSd}{4.65}  %
\newcommand{\AblDiffMatchabUar}{\ensuremath{-}9.32}  %
\newcommand{\AblLowerMatchabUar}{5}  %
\newcommand{\AblAbvSoftUar}{62.23}  %
\newcommand{\AblAbvSoftUarSd}{1.59}  %
\newcommand{\AblAbvSoftUarAB}{80.87}  %
\newcommand{\AblAbvSoftUarABSd}{7.62}  %
\newcommand{\AblDiffAbvSoftUar}{2.10}  %
\newcommand{\AblLowerAbvSoftUar}{0}  %
\newcommand{\AblAbvLsUar}{57.80}  %
\newcommand{\AblAbvLsUarSd}{2.16}  %
\newcommand{\AblAbvLsUarAB}{76.26}  %
\newcommand{\AblAbvLsUarABSd}{7.18}  %
\newcommand{\AblDiffAbvLsUar}{\ensuremath{-}2.33}  %
\newcommand{\AblLowerAbvLsUar}{5}  %
\newcommand{\AblAbvVonlyUar}{58.66}  %
\newcommand{\AblAbvVonlyUarSd}{1.63}  %
\newcommand{\AblAbvVonlyUarAB}{75.24}  %
\newcommand{\AblAbvVonlyUarABSd}{4.85}  %
\newcommand{\AblDiffAbvVonlyUar}{\ensuremath{-}1.47}  %
\newcommand{\AblLossAbvVonlyUar}{1.47}  %
\newcommand{\AblLowerAbvVonlyUar}{5}  %
\newcommand{\AblAbvAbtrainUar}{52.52}  %
\newcommand{\AblAbvAbtrainUarSd}{0.98}  %
\newcommand{\AblAbvAbtrainUarAB}{66.93}  %
\newcommand{\AblAbvAbtrainUarABSd}{1.73}  %
\newcommand{\AblDiffAbvAbtrainUar}{\ensuremath{-}7.61}  %
\newcommand{\AblLowerAbvAbtrainUar}{5}  %
\newcommand{\AblAbvMatchabUar}{47.21}  %
\newcommand{\AblAbvMatchabUarSd}{1.73}  %
\newcommand{\AblAbvMatchabUarAB}{60.36}  %
\newcommand{\AblAbvMatchabUarABSd}{1.36}  %
\newcommand{\AblDiffAbvMatchabUar}{\ensuremath{-}12.92}  %
\newcommand{\AblLowerAbvMatchabUar}{5}  %
\newcommand{\AblDiffAbtrainMatchabUar}{4.80}  %
\newcommand{\AblDiffAbvAbtrainMatchabUar}{5.31}  %
\newcommand{\XcMmaDfewToDfewUar}{65.91}  %
\newcommand{\XcMmaDfewToMafwUar}{62.80}  %
\newcommand{\XcMmaDfewToVidferUar}{44.64}  %
\newcommand{\XcMmaMafwToDfewUar}{62.26}  %
\newcommand{\XcMmaMafwToMafwUar}{63.52}  %
\newcommand{\XcMmaMafwToVidferUar}{45.47}  %
\newcommand{\XcMmaVidferToDfewUar}{48.46}  %
\newcommand{\XcNeutralPredMmaVidferToDfew}{42.9}
\newcommand{\XcNeutralTrueDfew}{22.8}
\newcommand{\XcMmaVidferToMafwUar}{52.06}  %
\newcommand{\XcMmaVidferToVidferUar}{57.95}  %
\newcommand{\XcAbvDfewToDfewUar}{66.68}  %
\newcommand{\XcAbvDfewToMafwUar}{61.99}  %
\newcommand{\XcAbvDfewToVidferUar}{45.41}  %
\newcommand{\XcAbvMafwToDfewUar}{64.34}  %
\newcommand{\XcAbvMafwToMafwUar}{64.07}  %
\newcommand{\XcAbvMafwToVidferUar}{47.62}  %
\newcommand{\XcAbvVidferToDfewUar}{48.05}  %
\newcommand{\XcAbvVidferToMafwUar}{52.73}  %
\newcommand{\XcAbvVidferToVidferUar}{60.13}  %
\newcommand{\XcDropIntoVidferMin}{12.5}  %
\newcommand{\XcDropIntoVidferMax}{14.7}
\newcommand{\XcDropFromVidferMin}{11.3}  %
\newcommand{\XcDropFromVidferMax}{18.6}
\newcommand{\XcDropDfewMafwMin}{0.7}  %
\newcommand{\XcDropDfewMafwMax}{3.7}
\newcommand{\XcGoldN}{254}  %
\newcommand{\XcGoldUarDiffMma}{\ensuremath{-}5.1}  %
\newcommand{\XcGoldUarDiffAbv}{\ensuremath{-}3.5}  %

\newcommand{\GoldMmaHardUar}{58.7}  %
\newcommand{\GoldMmaHardNll}{0.91}  %
\newcommand{\GoldMmaHardCe}{1.21}  %
\newcommand{\GoldMmaSoftUar}{57.7}  %
\newcommand{\GoldMmaSoftNll}{0.75}  %
\newcommand{\GoldMmaSoftCe}{0.88}  %
\newcommand{\GoldMmaLsUar}{55.5}  %
\newcommand{\GoldMmaLsNll}{0.88}  %
\newcommand{\GoldMmaLsCe}{1.01}  %
\newcommand{\GoldMatchabUar}{51.6}  %
\newcommand{\GoldMatchabNll}{1.08}  %
\newcommand{\GoldMatchabCe}{1.33}  %
\newcommand{\GoldAbtrainUar}{50.5}  %
\newcommand{\GoldAbtrainNll}{1.26}  %
\newcommand{\GoldAbtrainCe}{1.68}  %
\newcommand{\GoldAbvHardUar}{57.2}  %
\newcommand{\GoldAbvHardNll}{0.97}  %
\newcommand{\GoldAbvHardCe}{1.26}  %
\newcommand{\GoldAbvSoftUar}{54.7}  %
\newcommand{\GoldAbvSoftNll}{0.75}  %
\newcommand{\GoldAbvSoftCe}{0.88}  %
\newcommand{\GoldAbvLsUar}{55.1}  %
\newcommand{\GoldAbvLsNll}{0.90}  %
\newcommand{\GoldAbvLsCe}{1.01}  %
\newcommand{\GoldVonlyUar}{51.3}  %
\newcommand{\GoldVonlyNll}{0.91}  %
\newcommand{\GoldVonlyCe}{1.12}  %
\newcommand{\GoldAbvVonlyUar}{52.5}  %
\newcommand{\GoldAbvVonlyNll}{0.94}  %
\newcommand{\GoldAbvVonlyCe}{1.19}  %
\newcommand{\GoldAbvMatchabUar}{48.3}  %
\newcommand{\GoldAbvMatchabNll}{1.14}  %
\newcommand{\GoldAbvMatchabCe}{1.38}  %
\newcommand{\GoldAbvAbtrainUar}{50.1}  %
\newcommand{\GoldAbvAbtrainNll}{1.37}  %
\newcommand{\GoldAbvAbtrainCe}{1.74}  %
\newcommand{\GoldCthreeUar}{37.2}  %
\newcommand{\GoldMaeUar}{56.1}  %
\newcommand{\GoldWavlmUar}{31.1}  %
\newcommand{\GoldEvecUar}{37.0}  %
\newcommand{\GoldRandomDiffEvecCthreeUar}{\ensuremath{-}11.0}  %
\newcommand{\GoldRandomDropVonlyUar}{12.5}  %
\newcommand{\GoldRandomDropAbvVonlyUar}{8.1}  %
\newcommand{\GoldDiffMmaSoftUar}{\ensuremath{-}1.0}  %
\newcommand{\GoldDiffAbvSoftUar}{\ensuremath{-}2.5}  %
\newcommand{\GoldDropVonlyUar}{7.4}  %
\newcommand{\GoldDropAbvVonlyUar}{4.7}  %
\newcommand{\GoldSeedMmaSoftUarMin}{\ensuremath{-}1.0}  %
\newcommand{\GoldSeedMmaSoftUarMax}{1.8}
\newcommand{\NumSoftSeeds}{3}

\newcommand{\NumLlmRetest}{500}  %
\newcommand{\LlmRetestSameTop}{94.2}  %
\newcommand{\LlmRetestKappa}{0.92}  %
\newcommand{\LlmRetestMeanAbsDiff}{0.017}  %
\newcommand{\LlmReasoningEffort}{none}  %
\newcommand{\LlmImageDetail}{low}

\newcommand{\LitDfewClips}{16{,}372}  %
\newcommand{\LitDfewAnnotators}{10}  %
\newcommand{\LitFervClips}{38{,}935}  %
\newcommand{\LitFervScenarios}{4}  %
\newcommand{\LitMafwClips}{10{,}045}  %
\newcommand{\LitMafwSingle}{11}  %
\newcommand{\LitMeldUtterances}{13{,}708}  %
\newcommand{\LitMoseiSegments}{23{,}453}  %
\newcommand{\LitMerLabelled}{3{,}373}  %
\newcommand{\LitMerUnlabelled}{73{,}148}  %
\newcommand{\LitVisecSamples}{5{,}280}  %
\newcommand{\LitVisecSpeakers}{147}  %
\newcommand{\LitViserSamples}{2{,}764}  %
\newcommand{\LitCheoSegments}{5{,}844}  %
\newcommand{\LitCheoPlays}{7}  %
\newcommand{\LitVigoComments}{20{,}664}  %
\newcommand{\LitVigoClasses}{27}  %
\newcommand{\LitMmaDfewUar}{66.61}  %
\newcommand{\LitAbvDfewUar}{67.52}  %
\newcommand{\LitCthreeDfewUar}{42.74}  %
\newcommand{\LitMaeDfewUar}{63.41}  %

\newcommand{\NumRandomTierBCorrect}{62}   %
\newcommand{\NumRandomErr}{30}            %
\newcommand{\NumRandomErrInReview}{26}    %
\newcommand{\NumRandomErrAccepted}{4}     %
\newcommand{\NumRandomErrRandomReview}{14.8} %

\newcommand{\TwoStepN}{327}             %
\newcommand{\TwoStepAccWith}{75.8}      %
\newcommand{\TwoStepUarWith}{67.0}
\newcommand{\TwoStepUarWithout}{65.6}

\newcommand{\LitDfewSingle}{12{,}059}  %
\newcommand{\LitVsmecSentences}{6{,}927}  %

\newcommand{\NumDevInRelease}{73}         %
\newcommand{\NumTestRandomMajority}{136}  %
\newcommand{\NumDevTestSharedChannels}{22} %
\newcommand{\NumDevTestSharedVideos}{8}
\newcommand{\NumTestSharedChannelClips}{165} %
\newcommand{\NumTestNewChannelClips}{89}  %
\newcommand{\NumTestNewChannels}{55}
\newcommand{\AccSoftNewChannels}{78.7}
\newcommand{\AccSoftSharedChannels}{71.5}
\newcommand{\AccSoftAllMajority}{73.8}   %
\newcommand{\NumRandomDisgust}{2}        %
\newcommand{\NumRandomFear}{3}
\newcommand{\NumRandomErrGptOrder}{19}   %
\newcommand{\NumRandomErrLeftGpt}{14}    %
\newcommand{\NumRandomErrLeftGptOrder}{11} %
\newcommand{\NumRandomErrLeftGptLabel}{10} %
\newcommand{\DiffFoundFusionRandom}{11.2}
\newcommand{\DiffFoundFusionGpt}{7}
\newcommand{\CtrlVoteAcc}{69.7}
\newcommand{\CtrlVoteUar}{57.8}
\newcommand{\CtrlVoteLeft}{14}
\newcommand{\CtrlEqualAcc}{70.1}
\newcommand{\CtrlEqualUar}{66.6}
\newcommand{\CtrlEqualLeft}{3}
\newcommand{\CtrlSpecAcc}{49.6}
\newcommand{\CtrlSpecUar}{55.1}
\newcommand{\CtrlSpecLeft}{21}
\newcommand{\CtrlPairAcc}{76.8}
\newcommand{\CtrlPairUar}{64.6}
\newcommand{\CtrlPairLeft}{8}
\newcommand{\CtrlTOneAcc}{74.0}
\newcommand{\CtrlTOneUar}{68.5}
\newcommand{\CtrlTOneLeft}{4}
\newcommand{\CtrlTOneEce}{0.370}
\newcommand{\CtrlNoFaceAcc}{74.4}
\newcommand{\CtrlNoFaceUar}{68.6}
\newcommand{\CtrlNoFaceLeft}{4}   %
\newcommand{\CtrlNoVoiceAcc}{77.2}
\newcommand{\CtrlNoVoiceUar}{70.0}
\newcommand{\CtrlNoVoiceLeft}{6} %
\newcommand{\CtrlNoAuAcc}{74.0}
\newcommand{\CtrlNoAuUar}{65.9}
\newcommand{\CtrlNoAuLeft}{5}         %
\newcommand{\CtrlNoGptAcc}{62.2}
\newcommand{\CtrlNoGptUar}{58.1}
\newcommand{\CtrlNoGptLeft}{10}
\newcommand{\CtrlNoSonnetAcc}{65.4}
\newcommand{\CtrlNoSonnetUar}{65.1}
\newcommand{\CtrlNoSonnetLeft}{8}
\newcommand{\DiffAccSoftGptRandom}{8.5}
\newcommand{\UarMatchLow}{54.7}
\newcommand{\UarNoMatchLow}{60.0}

\newcommand{\CsHseHappy}{0.84}
\newcommand{\CsHseSad}{0.57}
\newcommand{\CsHseNeutral}{0.68}
\newcommand{\CsHseAngry}{0.66}
\newcommand{\CsHseSurprise}{0.51}
\newcommand{\CsHseDisgust}{0.57}
\newcommand{\CsHseFear}{0.64}
\newcommand{\CsEvecHappy}{0.68}
\newcommand{\CsEvecSad}{0.58}
\newcommand{\CsEvecNeutral}{0.56}
\newcommand{\CsEvecAngry}{0.58}
\newcommand{\CsEvecSurprise}{0.57}
\newcommand{\CsEvecDisgust}{0.64}
\newcommand{\CsEvecFear}{0.47}
\newcommand{\CsLibreHappy}{0.68}
\newcommand{\CsLibreSad}{0.49}
\newcommand{\CsLibreNeutral}{0.51}
\newcommand{\CsLibreAngry}{0.49}
\newcommand{\CsLibreSurprise}{0.53}
\newcommand{\CsLibreDisgust}{0.68}
\newcommand{\CsLibreFear}{0.47}
\newcommand{\CsGptHappy}{0.90}
\newcommand{\CsGptSad}{0.58}
\newcommand{\CsGptNeutral}{0.79}
\newcommand{\CsGptAngry}{0.90}
\newcommand{\CsGptSurprise}{0.74}
\newcommand{\CsGptDisgust}{0.97}
\newcommand{\CsGptFear}{0.73}
\newcommand{\CsSonnetHappy}{0.85}
\newcommand{\CsSonnetSad}{0.57}
\newcommand{\CsSonnetNeutral}{0.75}
\newcommand{\CsSonnetAngry}{0.82}
\newcommand{\CsSonnetSurprise}{0.66}
\newcommand{\CsSonnetDisgust}{0.72}
\newcommand{\CsSonnetFear}{0.78}
\newcommand{\CtrlVoteFOne}{56.1}
\newcommand{\CtrlEqualFOne}{61.4}
\newcommand{\CtrlSpecFOne}{44.8}
\newcommand{\CtrlPairFOne}{67.2}
\newcommand{\CtrlTOneFOne}{64.0}
\newcommand{\CtrlNoFaceFOne}{65.4}
\newcommand{\CtrlNoVoiceFOne}{68.4}
\newcommand{\CtrlNoAuFOne}{64.4}
\newcommand{\CtrlNoGptFOne}{52.2}
\newcommand{\CtrlNoSonnetFOne}{57.4}
\newcommand{\NumNoLibreRelease}{55}  %
\newcommand{\CtrlNoSonnetDrop}{8.7}  %
\newcommand{\CtrlNoGptDrop}{11.8}    %
\newcommand{\NumChannelMemberships}{910}  %

\newcommand{\MinThresholdDev}{10}       %
\newcommand{\MinCurveClips}{20}          %
\newcommand{\MinPrintedShare}{6}         %

\newcommand{\NumBaselines}{6}             %
\newcommand{\NumGoldBaselines}{\number\numexpr\NumBaselines-1\relax} %
\newcommand{\NumRandomReleasedNoMaj}{18}  %
\newcommand{\NumRandomNoMajAccepted}{6}   %
\newcommand{\PctRandomNoMajVoteMatch}{31} %
\newcommand{\RankEqualFound}{27}          %
\newcommand{\RankTOneFound}{26}           %
\newcommand{\DiffFoundFusionEqual}{$-1$}  %
\newcommand{\DiffFoundFusionTOne}{0}
\newcommand{\NumDevSad}{2}                %
\newcommand{\NumDevSurprise}{3}
\newcommand{\NumCsSparse}{8}              %
\newcommand{\NumCsCells}{35}              %
\newcommand{\SeedMmaSoftNllMean}{$-0.16$}
\newcommand{\SeedMmaSoftCeMean}{$-0.33$}
\newcommand{\SeedMmaSoftFoldUarMean}{+3.0} %
\newcommand{\NumGoldAll}{500}  %
\newcommand{\LitVimerAnnotators}{3}  %
\newcommand{\LitVimerClasses}{7}     %
\newcommand{\LitFervPlusClips}{33{,}467}  %
\newcommand{\NumExtraEqualErrors}{10}   %
\newcommand{\NumTestNoMajVotes}{33}     %
\newcommand{\VoteCeNoMajTOne}{1.78}
\newcommand{\VoteCeNoMajSoft}{2.11}
\newcommand{\NumTestWithVotes}{287}     %
\newcommand{\VoteCeAllTOne}{1.29}
\newcommand{\VoteCeAllSoft}{1.06}
\newcommand{\RankBudgetLow}{25}
\newcommand{\RankBudgetMid}{50}  %
\newcommand{\RankReleaseLow}{13}
\newcommand{\RankReleaseMid}{22}
\newcommand{\RankEqualLow}{10}
\newcommand{\RankEqualMid}{22}
\newcommand{\RankTOneLow}{12}
\newcommand{\RankTOneMid}{21}
\newcommand{\RankEntropyLow}{12}
\newcommand{\RankEntropyMid}{19}
\newcommand{\RankEntropyFull}{26}
\newcommand{\RankGptLow}{11}
\newcommand{\RankGptMid}{18}
\newcommand{\RankSonnetLow}{9}
\newcommand{\RankSonnetMid}{16}
\newcommand{\RankSonnetFull}{19}
\newcommand{\RankRandomLow}{5.8}
\newcommand{\RankRandomMid}{11.5}  %
\newcommand{\DiffFoundFusionEntropy}{0}
\newcommand{\DiffFoundFusionSonnet}{7}
\newcommand{\NumRefDiffer}{66}          %
\newcommand{\RefMmaMachineDiff}{3.9}
\newcommand{\RefAbvMachineDiff}{\ensuremath{-}0.6}

\newcommand{\CountWord}[1]{\ifcase\numexpr#1\relax zero\or one\or two\or three\or four\or five\or six\or seven\or eight\or nine\else\number\numexpr#1\relax\fi}
\newcommand{\NumLeadingChannels}{3} %
\newcommand{\PctAllSources}{100.0} %
\newcommand{\KappaClassMin}{0.31} %
\newcommand{\KappaClassMax}{0.68} %
\newcommand{\CsSparseMinClips}{five} %
\newcommand{\PctNoVoiceMeasure}{2.2} %
\newcommand{\CsChance}{0.5}            %

\newcommand{\papertitle}{VI-DFER: A Vietnamese audio-visual dataset for dynamic facial expression recognition with soft labels}

\journal{Engineering Applications of Artificial Intelligence}

\begin{document}

\begin{frontmatter}
\title{\papertitle}

\author[fptai]{Cong Khanh Nguyen\fnref{equal}}
\ead{khanhncse190752@fpt.edu.vn}

\author[fptai]{Vu Nhat Minh Pham\fnref{equal}}
\ead{minhpvnse180448@fpt.edu.vn}

\author[fptai]{Minh Tuan Le\fnref{equal}}
\ead{tuanlmse184475@fpt.edu.vn}

\author[fptai]{Van Thong Huynh\corref{cor1}}
\ead{thonghv4@fe.edu.vn}

\cortext[cor1]{Corresponding author. Department of Artificial Intelligence, FPT University, Lot E2a-7, D1 Street,
High-Tech Park, Tang Nhon Phu Ward, Ho Chi Minh City 71216, Vietnam.}
\fntext[equal]{These authors contributed equally to this work.}

\affiliation[fptai]{organization={Department of Artificial Intelligence, FPT University},
            addressline={Lot E2a-7, D1 Street, High-Tech Park, Tang Nhon Phu Ward},
            city={Ho Chi Minh City},
            postcode={71216},
            country={Vietnam}}

\begin{abstract}
Audio-visual emotion benchmarks are mostly in English or Chinese. To cover Vietnamese, we present the Vietnamese Dynamic Facial Expression Recognition dataset (VI-DFER): \NumClips{} in-the-wild speech clips (\NumHours{} hours) from \NumChannels{} YouTube channels. Each clip has a main face track, scene audio, and a transcript. For every clip, \CountWord{\NumLlmAnnotators} multimodal large language models and \CountWord{\NumOpenAnnotators} face, voice, and action-unit models score \CountWord{\NumClasses} emotion classes. Native speakers label \NumGoldAll{} gold clips, divided into development and test sets. On development clips, we weight the models by class-specific reliability and calibrate their combined scores to human vote shares, giving the soft label. The hard label is the human majority for \NumTierA{} clips and otherwise the machine label, the top soft-label class. We select and evaluate this combination on the same gold test set. On \NumTestInRelease{} test clips with a human majority, \AccSoft\% of machine labels match the majority. Of the \NumTestRandomInRelease{} sampled at random, \NumRandomTierBCorrect{} of \NumRandomTierB{} machine labels that meet a confidence threshold match. The \NumRandomTierC{} clips below the threshold, flagged for review, contain \NumRandomErrInReview{} of \NumRandomErr{} errors, against \NumRandomErrRandomReview{} expected by chance. We benchmark \CountWord{\NumBaselines} audio, visual, and audio-visual baselines on \CountWord{\NumFolds} channel-disjoint folds. Unweighted average recall (UAR) against hard labels ranges from \BaseAmaeUar\% for AudioMAE to \BaseAbvUar\% for ABVnet. Against human majorities, training without audio lowers both audio-visual baselines' UAR by \GoldDropAbvVonlyUar{} to \GoldDropVonlyUar{} points, and soft-label training gives no consistent UAR gain despite lower cross-entropy against human votes. VI-DFER supports benchmarking recognizers and evaluating rules that flag clips for review.

\end{abstract}

\end{frontmatter}

\section{Introduction}
\label{sec:introduction}

Dynamic facial expression recognition assigns an emotion class to the person shown in a short video clip~\citep{jiang2020dfew,wang2022ferv39k,liu2022mafw}. Interactive systems can combine facial expressions with tone of voice and spoken words~\citep{hazmoune2024review}. For example, speech emotion recognition~\citep{jia2025ser} could help an in-vehicle assistant detect anger in a driver's voice. Visual recognizers follow changes in the face across frames~\citep{huang2024dfer}, and audio-visual models such as MMA-DFER~\citep{chumachenko2024mmadfer} also use the soundtrack of the clip. Facial expression models can lose accuracy when recording conditions differ from those of their training data~\citep{tutuianu2024benchmark}. Language adds a further difference for vocal cues. Pitch conveys emotion in English, while in Vietnamese, as in Mandarin, pitch also distinguishes word meanings~\citep{thanh2024visec}. Recognizers for Vietnamese speakers therefore need clips that keep the face together with the Vietnamese speech heard at the same time.

Public audio-visual emotion benchmarks with speech are mostly in English, such as MELD~\citep{poria2019meld} and CMU-MOSEI~\citep{zadeh2018mosei}, or in Chinese, such as MER 2023~\citep{lian2023mer}. Public Vietnamese emotion resources cover speech~\citep{thanh2024visec,nguyen2026viser}, social media text~\citep{ho2020uitvsmec,tran2026vigoemotions}, and faces in traditional theater~\citep{cheofamo2026}. The closest Vietnamese resource, ViMER-Tri~\citep{thi2025vimertri}, labels utterances with a speaking-face track, speech, and a transcript. A label for the main face instead also covers a listener who reacts while another person speaks. Public Vietnamese benchmarks for dynamic facial expression recognition on continuous face video with speech remain scarce.

Emotion labels for such clips are costly to collect and often ambiguous. DFEW~\citep{jiang2020dfew} collected \LitDfewAnnotators{} human annotations per clip, an effort that is costly to repeat for each new language. Observers often disagree about the emotion in an in-the-wild clip. For image classification, training on the distribution of human labels instead of a single class improves robustness~\citep{peterson2019cifar10h}. AffectNet+~\citep{fard2024affectnetplus} and FERV39k-Plus~\citep{kawamura2025fervplus} provide soft labels for facial expressions, which give a probability for each class.

Large language models can annotate text at a fraction of the cost of crowd workers~\citep{gilardi2023chatgpt}, but their emotion labels for VI-DFER clips contain errors. People can instead label a small sample to measure how reliable each model is for each class. With a limited review budget, a dataset curator then needs a rule that selects the clips most likely to carry a wrong label. Model uncertainty can allocate text items to human annotators~\citep{li2023coannotating}, and RACR~\citep{jiang2026racr} ranks dynamic facial expression clips by estimated risk for human review.

\begin{figure*}[!t]
  \centering
  \includegraphics[width=0.8\textwidth]{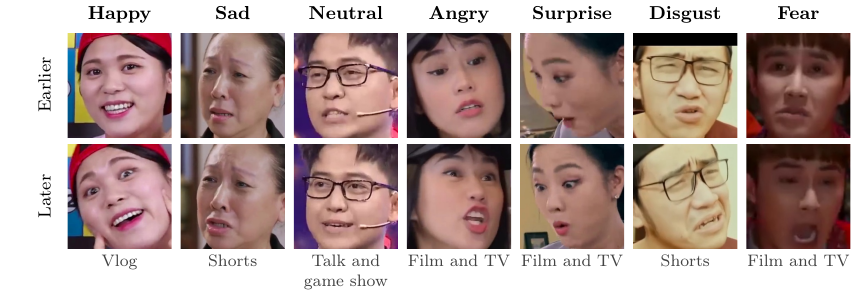}
  \caption{Each column shows the main face at two times in one gold test clip, on which all \CountWord{\NumHumanAnnotators} annotators chose the class shown. Labels below give the source type.}
  \label{fig:teaser}
\end{figure*}

\begin{figure*}[!t]
  \centering
  \begin{tikzpicture}[font=\sffamily\fontsize{7}{8.2}\selectfont, >={Stealth[length=1.5mm]}, x=1cm, y=1cm,
  lbl/.style={align=center, inner sep=0.5pt},
  head/.style={lbl, font=\sffamily\fontsize{8}{9}\selectfont\bfseries},
  flow/.style={->, semithick, cSlate, shorten <=1.2mm, shorten >=1.2mm},
  gold/.style={semithick, densely dashed, cSlate},
  chip/.style={draw=cSlate!60, rounded corners=1pt, inner sep=1.1pt, minimum height=3.3mm},
  badge/.style={rounded corners=1.5pt, minimum width=2.4cm, text width=2.2cm, minimum height=5.8mm, anchor=west, inner sep=1.5pt, align=left}]
\def\ym{0.55}%
\node[anchor=base west, font=\sffamily\fontsize{8}{9}\selectfont\bfseries, inner sep=0pt] at (0,1.62) {(a) Dataset construction};
\node[inner sep=0pt] (yt) at (0.8,\ym) {\textcolor{cRed}{\fontsize{17}{17}\selectfont\faYoutube}};
\node[head] (ytl) at (0.8,-0.08) {YouTube};
\node[lbl, below=0mm of ytl] (ytl2) {\NumVideos{} videos\\ \NumChannels{} channels};
\begin{scope}[shift={(2.489,\ym)}]
  \foreach \d in {0.14,0.07} \draw[cSlate!50, fill=white, rounded corners=1pt] (-0.38+\d,-0.28+\d) rectangle (0.26+\d,0.26+\d);
  \draw[cSlate, fill=cPale, rounded corners=1pt] (-0.38,-0.28) rectangle (0.26,0.26);
  \node at (-0.06,-0.01) {\textcolor{cBlue}{\fontsize{11}{11}\selectfont\faUser}};
  \node[inner sep=0pt] (wave) at (0.58,0.11) {\textcolor{cSlate}{\faWaveSquare}};
  \node[inner sep=0pt] at (0.58,-0.17) {\textcolor{cSlate}{\faAlignLeft}};
  \coordinate (clipW) at (-0.38,0); \coordinate (clipE) at (0.72,0);
\end{scope}
\node[head] (nclip) at (2.639,-0.08) {\NumClips{} clips};
\node[lbl, below=0mm of nclip] {face track, scene\\ audio, transcript};
\begin{scope}[shift={(5.168,\ym)}]
  \node[chip, fill=white] (cv) at (0,-0.2) {Voice};
  \node[chip, fill=white, anchor=east] (cf) at ([xshift=-0.6mm]cv.west) {Face};
  \node[chip, fill=white, anchor=west] (cau) at ([xshift=0.6mm]cv.east) {AU};
  \node[chip, fill=cBlue, text=white, draw=cBlue, anchor=east] at (-0.03,0.2) {MLLM};
  \node[chip, fill=cBlue, text=white, draw=cBlue, anchor=west] at (0.03,0.2) {MLLM};
\end{scope}
\node[head] (nann) at (5.168,-0.08) {\NumMachineAnnotators{} annotators};
\node[lbl, below=0mm of nann] {\NumLlmAnnotators{} MLLMs,\\ \NumOpenAnnotators{} open models};
\node[inner sep=0pt] (fus) at (7.209,\ym) {\textcolor{cBlue}{\fontsize{13}{13}\selectfont\faSlidersH}};
\node[head] (nfus) at (7.209,-0.08) {Fusion};
\node[lbl, below=0mm of nfus] (nfus2) {class weights,\\ temperature $T$};
\begin{scope}[shift={(8.45,0.27)}]
  \foreach \q [count=\i] in {0.74,0.06,0.09,0.04,0.04,0.01,0.02} {\pgfmathsetmacro{\h}{0.8*\q}
    \ifnum\i=1 \fill[cBlue] ({(\i-1)*0.15},0) rectangle ++(0.11,\h);
    \else \fill[cGrayBlue] ({(\i-1)*0.15},0) rectangle ++(0.11,\h); \fi}
  \draw[cSlate] (-0.04,0) -- (1.04,0);
  \draw[cOrange, thick, densely dashed] (-0.04,{0.8*\TauB}) -- (1.04,{0.8*\TauB}) node[right, inner sep=1pt, text=cOrange] (tau) {$\tau$};
  \node[lbl, anchor=south] at (0.055,{0.8*0.74}) {$\hat{p}$};
  \coordinate (softW) at (-0.04,0.28);
\end{scope}
\coordinate (softE) at ([xshift=0.5mm]tau.east |- 0,\ym);
\node[head] (nsoft) at (8.95,-0.08) {Soft label};
\node[lbl, below=0mm of nsoft] {\NumClasses{} classes,\\ top value $\hat{p}$};
\node[badge, fill=cSlate, text=white] (tA) at (10.95,{\ym+0.74}) {\faUsers\ \textbf{A}\ \ \NumTierA\\[-0.4ex] human majority};
\node[badge, fill=cBlue, text=white] (tB) at (10.95,\ym) {\faCheck\ \textbf{B}\ \ \NumTierB\\[-0.4ex] $\hat{p} \ge \tau$};
\node[badge, fill=cOrange, text=black] (tC) at (10.95,{\ym-0.74}) {\faFlag\ \textbf{C}\ \ \NumTierC{}\ \ review\\[-0.4ex] $\hat{p} < \tau$ (\PctTierC\%)};
\node[anchor=base, font=\sffamily\fontsize{8}{9}\selectfont\bfseries, inner sep=0pt] at (tA.north |- 0,1.62) {Label tiers};
\draw[flow] (yt.east) -- (clipW |- 0,\ym);
\draw[flow] (clipE |- 0,\ym) -- (cf.west |- 0,\ym);
\draw[flow] (cau.east |- 0,\ym) -- (fus.west);
\draw[flow] (fus.east) -- (softW |- 0,\ym);
\coordinate (fork) at (10.45,\ym);
\draw[semithick, cSlate, shorten <=1.2mm] (softE) -- (fork);
\draw[flow, shorten <=0mm] (fork) -- (tB.west);
\draw[flow, shorten <=0mm] (fork) |- (tC.west);
\node[inner sep=0pt] (gh) at (2.9,-1.36) {\textcolor{cSlate}{\fontsize{10}{10}\selectfont\faUsers}};
\node[lbl, anchor=west, align=left] (ghl) at (3.2,-1.36) {\textbf{Gold sets}, \NumHumanAnnotators{} annotators per clip:\\ dev \NumDevGold{} clips, test \NumTestGold{} clips};
\coordinate (gy) at (0,-1.36);
\coordinate (rx) at (13.62,0);
\draw[gold, ->, shorten >=0.4mm] ([xshift=1mm]ghl.east) -- (rx |- gy) |- (tA.east);
\draw[gold, ->] (nfus2.south |- gy) -- ([yshift=-0.8mm]nfus2.south);
\node[lbl, anchor=south west, text=cSlate] at ([xshift=1mm]nfus2.south |- gy) {dev: fit weights, $T$, $\tau$};
\node[lbl, anchor=south east, text=cSlate] at ([xshift=-1mm]rx |- gy) {majority labels};
\draw[cSlate!25] (0,-1.72) -- (13.62,-1.72);
\node[anchor=base west, font=\sffamily\fontsize{8}{9}\selectfont\bfseries, inner sep=0pt] at (0,-2.08) {(b) Review rule on gold test clips};
\node[anchor=base east, text=cSlate, inner sep=0pt] at (13.62,-2.08) {\NumTestRandomInRelease{} random-stratum test clips with a majority, scored by machine label};
\def\u{0.08}
\pgfmathtruncatemacro{\accErr}{\NumRandomTierB-\NumRandomTierBCorrect}
\pgfmathtruncatemacro{\belowOk}{\NumRandomTierC-\NumRandomErrInReview}
\begin{scope}[shift={(1.52,-2.5)}]
  \node[anchor=east] at (-0.08,0) {$\hat{p} \ge \tau$: \NumRandomTierB};
  \fill[cGrayBlue] (0,-0.15) rectangle ({\NumRandomTierBCorrect*\u},0.15);
  \node at ({\NumRandomTierBCorrect*\u/2},0) {\NumRandomTierBCorrect};
  \fill[cRed] ({\NumRandomTierBCorrect*\u},-0.15) rectangle ({\NumRandomTierB*\u},0.15);
  \node[anchor=west] at ({\NumRandomTierB*\u+0.03},0) {\accErr};
  \node[anchor=east] at (-0.08,-0.42) {$\hat{p} < \tau$: \NumRandomTierC};
  \fill[cGrayBlue] (0,-0.57) rectangle ({\belowOk*\u},-0.27);
  \node at ({\belowOk*\u/2},-0.42) {\belowOk};
  \fill[cRed] ({\belowOk*\u},-0.57) rectangle ({\NumRandomTierC*\u},-0.27);
  \node[text=white] at ({(\belowOk+\NumRandomTierC)*\u/2},-0.42) {\textbf{\NumRandomErrInReview}};
  \fill[cGrayBlue] (0,-0.9) rectangle ++(0.2,0.15); \node[anchor=west] at (0.24,-0.825) {matches majority};
  \fill[cRed] (2.6,-0.9) rectangle ++(0.2,0.15); \node[anchor=west] at (2.84,-0.825) {machine-label error};
\end{scope}
\node[lbl, text=cRed, font=\sffamily\fontsize{14}{14}\selectfont\bfseries] (big) at (10.75,-2.55) {\NumRandomErrInReview{} of \NumRandomErr};
\node[lbl, below=0.4mm of big] {machine-label errors fall below $\tau$\\ {\color{cSlate}random review of \NumRandomTierC{} clips: \NumRandomErrRandomReview{} expected}};
\end{tikzpicture}
  \caption{Overview of VI-DFER. (a) The \CountWord{\NumMachineAnnotators} annotators (MLLM: multimodal large language model; AU: facial action units) score \NumLabelled{} clips, \NumClips{} kept. Gold dev clips fit reliability weights, temperature $T$, and threshold $\tau$ on the top-class probability $\hat{p}$ (bar schematic, $\tau$ to scale). (b) Clips below $\tau$ hold most machine-label errors.}
  \label{fig:overview}
\end{figure*}
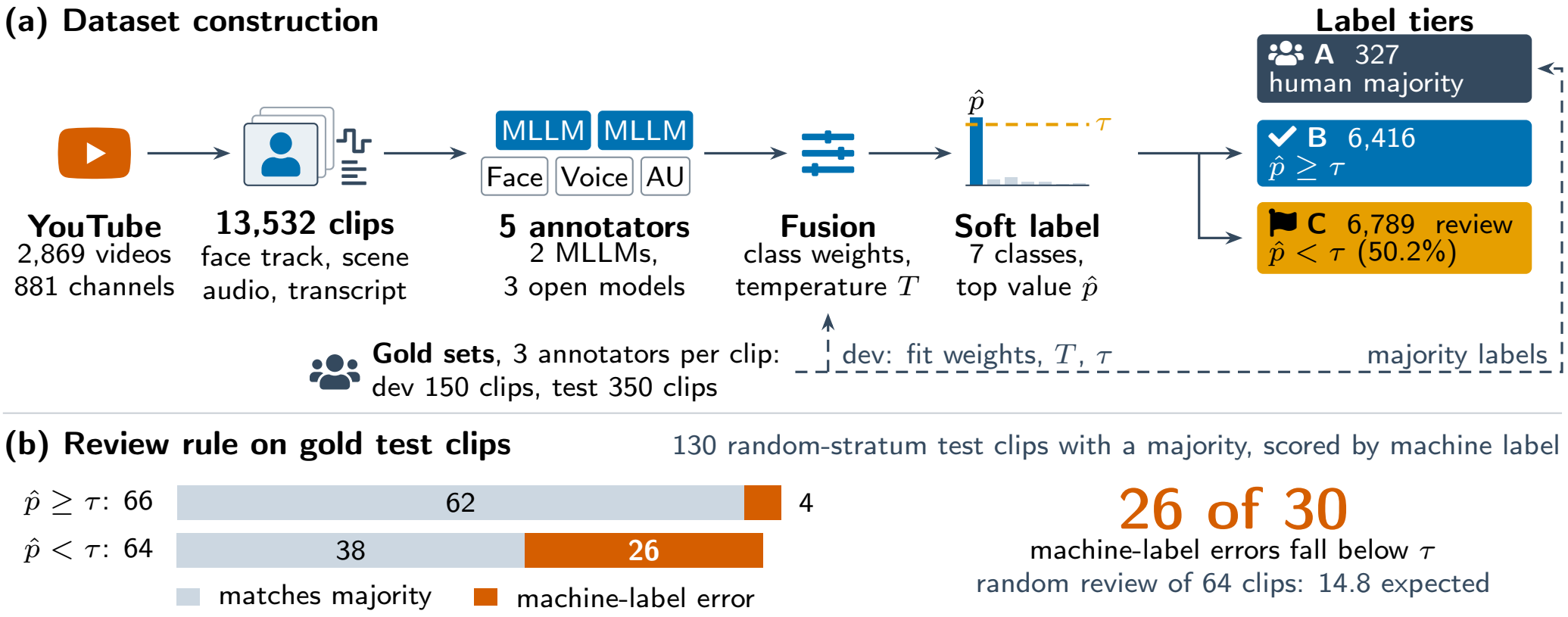

We present VI-DFER, a dataset of \NumClips{} clips (\NumHours{} hours) selected for Vietnamese speech from \NumVideos{} public YouTube videos on \NumChannels{} channels (\cref{fig:teaser}). Sources include film and television series, talk and game shows, vlogs, and Shorts. Each clip lasts \ClipDurMin{} to \ClipDurMax{}~s and pairs a continuous track of the main face, the face that dominates the shot, with scene audio and a transcript. A crop box covers every frame, and facial landmarks cover frames with a main-face detection. The label is the emotion that observers perceive in the main person. The \CountWord{\NumClasses} classes follow the order of DFEW~\citep{jiang2020dfew}, so DFEW model outputs require no remapping. Each clip also carries a Vietnamese description of the facial, vocal, and verbal cues of the emotion.

Each clip receives scores from \CountWord{\NumMachineAnnotators} model annotators (\cref{fig:overview}). The \CountWord{\NumLlmAnnotators} multimodal large language models use frames and the transcript, and the \CountWord{\NumOpenAnnotators} open-source models score the face, the voice, or facial action units. Gold development (dev) and test sets of \NumDevGold{} and \NumTestGold{} clips receive human labels: \CountWord{\NumHumanAnnotators} annotators independently choose an emotion for each clip or mark the clip unusable. As in AffectNet+~\citep{fard2024affectnetplus}, agreement with the human majority on the \NumDevMajority{} dev clips that have a majority sets a reliability weight for each annotator and class. On the same clips, temperature scaling~\citep{guo2017calibration} calibrates the combined scores to the shares of human votes. The resulting distribution is the soft label, and its most probable class is the machine label.

Every clip has a hard label. Gold clips with a human majority form tier A and take the majority label. The other clips keep the machine label. A threshold $\tau$ on the top-class probability of the soft label, set on the dev clips, places these clips in tier B if the probability reaches $\tau$ and in tier C otherwise. Tier C holds \PctTierC\% of the dataset, and these clips are flagged for human review.

The gold test set evaluates the labels and also serves to choose the combination of annotators. The random stratum samples clips in proportion to source-group size without model scores. The enriched stratum uses model scores to add rarer emotions. Machine labels match the human majority on \AccSoft\% of the \NumTestInRelease{} gold test clips in VI-DFER with a majority. Of these clips, \NumTestRandomInRelease{} belong to the random stratum. Without human labels, the threshold would flag \NumRandomTierC{} of them, with \NumRandomErrInReview{} of the \NumRandomErr{} machine-label errors, against \NumRandomErrRandomReview{} expected from a random review of the same size.

The benchmark splits VI-DFER into \CountWord{\NumFolds} folds that hold out whole channels. Unweighted average recall (UAR) gives each class equal weight and is the standard metric for imbalanced in-the-wild data~\citep{jiang2020dfew,liu2022mafw}. Each test fold is scored against the hard labels, both on the full test fold and on the A+B subset of tier A and B clips. Predictions on gold test clips, pooled across folds, are also scored against human majorities. Across \CountWord{\NumBaselines} audio, visual, and audio-visual baselines, mean UAR on the full test folds ranges from \BaseAmaeUar\% to \BaseAbvUar\%. Training without the soundtrack lowers the UAR of both audio-visual models against human majorities. Training on DFEW or MAFW and testing on VI-DFER, or the reverse, lowers UAR against the target corpus labels relative to training on the target corpus.

Which labels serve as the reference can change the conclusion about training labels, because hard labels outside tier A come from the soft label. Training MMA-DFER and ABVnet~\citep{yang2026abvnet} on soft labels instead of hard labels raises full-test UAR against hard labels. Against human majorities on gold test clips, the soft-label UAR change varies in sign across \CountWord{\NumSoftSeeds} MMA-DFER seeds. Soft-label training still lowers the negative log-likelihood (NLL) of the majority class and the cross-entropy (CE) against human vote shares at every MMA-DFER seed. The contributions of this work are as follows.
\begin{itemize}
  \item We assemble VI-DFER from \NumClips{} in-the-wild clips selected for Vietnamese speech. Each clip has a main face track, scene audio, a transcript, hard and soft labels for the \CountWord{\NumClasses} DFEW~\citep{jiang2020dfew} classes, a reliability tier, and a text description (\cref{sec:construction,sec:characterisation}).
  \item We weight model scores by per-class reliability, calibrate the combined scores to human vote shares, and use the top-class probability to select clips for review (\cref{sec:annotation}).
  \item We benchmark \CountWord{\NumBaselines} audio, visual, and audio-visual baselines on channel-disjoint folds against hard labels, and \CountWord{\NumGoldBaselines} of them against human majorities on gold test clips. Experiments cover training labels, scene audio, and transfer between corpora (\cref{sec:benchmark}).
\end{itemize}

\section{Related work}
\label{sec:related}

\paragraph{In-the-wild dynamic facial expression datasets}
Film and television clips are common in dynamic facial expression benchmarks. DFEW~\citep{jiang2020dfew} provides \LitDfewAnnotators{} human annotations per clip across \CountWord{\NumClasses} classes covering the basic emotions and neutral. FERV39k~\citep{wang2022ferv39k} spans \LitFervScenarios{} scenarios, and MAFW~\citep{liu2022mafw} includes audio, compound classes, and emotion captions. FERV39k-Plus~\citep{kawamura2025fervplus} uses human vote shares on FERV39k clips as soft targets for training with a mixing augmentation. VI-DFER adds clips selected for Vietnamese speech and provides soft labels by calibrating model scores to human votes.

\paragraph{Multimodal emotion datasets with speech and language}
MELD~\citep{poria2019meld} and CMU-MOSEI~\citep{zadeh2018mosei} pair English speech and text at the utterance level. MER 2023~\citep{lian2023mer} covers Chinese and includes \LitMerUnlabelled{} additional unlabeled samples. Most evaluations use English or Chinese resources~\citep{hazmoune2024review,nguyen2026serfusion}. EMER~\citep{lian2023emer}, OV-MER~\citep{lian2024ovmer}, and MER-Caption~\citep{lian2025affectgpt} describe emotion cues in free text with an open vocabulary. VI-DFER pairs Vietnamese text descriptions of the cues with DFEW-class labels for the perceived emotion of the main person in each clip.

\paragraph{Model annotators and soft labels}
On several text annotation tasks, ChatGPT~\citep{gilardi2023chatgpt} exceeds crowd-worker accuracy at a fraction of the cost. CoAnnotating~\citep{li2023coannotating} uses uncertainty to divide text annotation between people and models. Weak supervision~\citep{dawid1979em,ratner2017snorkel} combines noisy labels using estimates of source accuracy or reliability weights. For image classifiers, training on human label distributions improves robustness over training on single labels~\citep{peterson2019cifar10h}.

AffectNet+~\citep{fard2024affectnetplus} assigns soft labels to still images by weighting facial expression models by per-class reliability against human labels. VI-DFER follows this per-class weighting and applies the AffectNet+ difficulty groups (easy, challenging, and difficult) to tier A clips with human majorities. In concurrent work, RACR~\citep{jiang2026racr} uses a multimodal language model to generate distributions for DFEW, FERV39k, and MAFW clips. Paired critics estimate risk, and the highest-risk clips receive priority for human review. Unlike both, VI-DFER combines frame-and-transcript, face, voice, and facial action-unit scores, and a temperature fitted to human vote shares calibrates the combined scores. A threshold on the top calibrated probability flags clips for human review, and a random stratum of a human-labeled gold test set evaluates this rule. The benchmark also compares recognizers trained on soft, hard, and smoothed hard labels against human labels.

\paragraph{Vietnamese resources}
\label{sec:vietnamese}
Most public Vietnamese emotion resources cover a single modality (\cref{tab:prior}). UIT-VSMEC~\citep{ho2020uitvsmec} and ViGoEmotions~\citep{tran2026vigoemotions} label social media text, with \LitVigoClasses{} emotions in ViGoEmotions. ViSEC~\citep{thanh2024visec} covers speech from \LitVisecSpeakers{} speakers, and CheoFaMo~\citep{cheofamo2026} covers face sequences from \LitCheoPlays{} traditional Chèo plays. For speech from films, entertainment programs, and interviews, Nguyen et al.~\citep{nguyen2026viser} send low-confidence cases to a language model.

ViCocktail~\citep{nguyen2025vicocktail} pairs continuous face tracks with Vietnamese speech for speech recognition and has no emotion labels. ViMER-Tri~\citep{thi2025vimertri} evaluates a fusion model on film, podcast, and talk-show utterances with speaking-face tracks, Vietnamese speech, and transcripts. Its \LitVimerAnnotators{} annotators assign labels from \LitVimerClasses{} emotion classes. VI-DFER instead labels the main face, including listeners, with the DFEW classes.

\begin{table*}[!t]
  \centering
  \caption{Emotion datasets compared with VI-DFER. Media: V video or face sequences,
  A audio. Soft: votes, shares of the annotators' votes; scores, annotator ratings per class; model, calibrated model probabilities. Dashes: none or not reported. Sizes
  as reported. Among these, only ViMER-Tri and VI-DFER pair Vietnamese video with audio.}
  \label{tab:prior}
  \footnotesize
  \setlength{\tabcolsep}{3.5pt}
  \begin{tabular}{@{}lrllllc@{}}
    \toprule
    Dataset & Samples & Language & Media & Text & Labels from & Soft \\
    \midrule
    DFEW~\citep{jiang2020dfew}        & \LitDfewClips{}$^{d}$   & --         & V, A$^{a}$ & --           & human   & votes \\
    FERV39k~\citep{wang2022ferv39k}   & \LitFervClips           & --         & V          & --           & human   & -- \\
    FERV39k-Plus~\citep{kawamura2025fervplus} & \LitFervPlusClips & --       & V          & --           & human   & votes \\
    MAFW~\citep{liu2022mafw}          & \LitMafwClips & -- & V, A & descriptions & human   & scores \\
    MELD~\citep{poria2019meld}        & \LitMeldUtterances      & English    & V, A       & transcripts  & human   & -- \\
    CMU-MOSEI~\citep{zadeh2018mosei}  & \LitMoseiSegments       & English    & V, A       & transcripts  & human   & scores \\
    MER 2023~\citep{lian2023mer}      & \LitMerLabelled{}$^{b}$ & Chinese    & V, A       & transcripts$^{f}$  & human   & -- \\
    \midrule
    ViSEC~\citep{thanh2024visec}      & \LitVisecSamples        & Vietnamese & A          & --           & human   & -- \\
    Nguyen et al.~\citep{nguyen2026viser} & \LitViserSamples    & Vietnamese & A          & --           & human   & -- \\
    CheoFaMo~\citep{cheofamo2026}     & \LitCheoSegments        & Vietnamese & V          & --           & human   & -- \\
    UIT-VSMEC~\citep{ho2020uitvsmec}  & \LitVsmecSentences & Vietnamese & -- & comments & human   & -- \\
    ViGoEmotions~\citep{tran2026vigoemotions} & \LitVigoComments & Vietnamese & -- & comments & models, human & -- \\
    ViMER-Tri~\citep{thi2025vimertri} & --                      & Vietnamese & V, A       & transcripts$^{f}$  & human   & -- \\
    \midrule
    VI-DFER (ours)                    & \NumClips               & Vietnamese & V, A       & both$^{e}$ & models, human$^{c}$ & model \\
    \bottomrule
  \end{tabular}

  \raggedright\footnotesize $^{a}$~Audio released; benchmark is visual only. $^{b}$~Labeled training and validation samples. $^{c}$~Human labels for \NumGoldAll{} gold
  clips, which give the \NumTierA{} tier A hard labels. $^{d}$~\LitDfewSingle{} single-label clips. $^{e}$~Transcripts and descriptions. $^{f}$~Automatic speech recognition.
\end{table*}

\section{Dataset construction}
\label{sec:construction}

\subsection{Setting and sources}
\label{sec:sources}

VI-DFER follows DFEW~\citep{jiang2020dfew} and MAFW~\citep{liu2022mafw} in using short in-the-wild clips centered on a single main face. We use the DFEW classes, which comprise the six basic emotions and neutral. We selected clips for Vietnamese speech and screened out foreign-language, dubbed, and voice-over scenes. The clips come from four types of YouTube sources (\cref{tab:sources}). We sampled film and television series and talk and game shows from the official channels and playlists of Vietnamese broadcasters and studios. For each series, we selected at most \EpisodesPerSeries{} episodes spread over its run. Keyword searches identified vlogs and YouTube Shorts. We organized the sources into \NumSourceGroups{} groups, including family drama, crime drama, talk show, and food vlog. A channel list or a set of keywords defines each group. We chose some groups to increase the share of rare classes. Model annotator prompts never include the group, its keywords, or its intended class.

\begin{table*}[!t]
\centering
\footnotesize
\caption{Clips in VI-DFER by source. Duration, face height in clip frames before cropping, and sharpness are medians. Sharpness is the variance of the Laplacian on \QualityFrames{} face crops per clip (higher is sharper). Channels can contribute to several sources, giving \NumChannelMemberships{} channel memberships.}
\label{tab:sources}
\setlength{\tabcolsep}{2.5pt}
\begin{tabular}{@{}lrrrrrrr@{}}
\toprule
& & Share & & & Duration & Face height & \\
Source & Clips & (\%) & Videos & Channels & (s) & (px) & Sharpness \\
\midrule
Film and TV series & \NumFilmTv & \PctFilmTv & \NumVideosFilmTv & \NumChannelsFilmTv & \ClipDurMedianFilmTv & \FacePxMedianFilmTv & \SharpnessMedianFilmTv \\
Vlogs & \NumVlog & \PctVlog & \NumVideosVlog & \NumChannelsVlog & \ClipDurMedianVlog & \FacePxMedianVlog & \SharpnessMedianVlog \\
Talk and game shows & \NumTalk & \PctTalk & \NumVideosTalk & \NumChannelsTalk & \ClipDurMedianTalk & \FacePxMedianTalk & \SharpnessMedianTalk \\
YouTube Shorts & \NumShorts & \PctShorts & \NumVideosShorts & \NumChannelsShorts & \ClipDurMedianShorts & \FacePxMedianShorts & \SharpnessMedianShorts \\
\midrule
All sources & \NumClips & \PctAllSources & \NumVideos & \NumChannels & \ClipDurMedian & \FacePxMedian & \SharpnessMedian \\
\bottomrule
\end{tabular}
\end{table*}

We required an available video version with a short side of at least \FetchRes{} pixels and a frame rate of at least \MinFps{} frames per second. We excluded videos whose titles indicated an obituary, trailer, behind-the-scenes footage, compilation, children's program, or dubbed content. To limit each video's contribution, we took at most \MaxClipsPerVideoFilm{} clips per film or television video and \MaxClipsPerVideoOther{} per other video. Across videos, the median contribution is \ClipsPerVideoMedian{} clips and the maximum \ClipsPerVideoMax. The largest channel contributes \TopChannelPct\% of the clips and the \CountWord{\NumLeadingChannels} largest together contribute \TopThreeChannelsPct\%.

\subsection{Clip selection and filtering}
\label{sec:acquisition}

Each video passes through four steps. A low-resolution scan proposes candidate windows within single shots, selection picks clips among these windows, preparation extracts each clip's face track and audio, and exclusion criteria remove unsuitable labeled clips.

\paragraph{Candidate windows}
Candidate windows come from a scan of a low-resolution copy of each video, with a short side of at most \ScanRes{} pixels. Each window lies
within a single shot detected by PySceneDetect~\citep{pyscenedetect} (threshold \SceneThreshold). YuNet~\citep{wu2023yunet}
detects faces in frames sampled at \ScanFps{} frames per second, and box overlap links the detections within each shot.
At \FetchRes{}p, the square root of the main-face box area must be at least \MinFaceSide{} pixels, and the box area must be at least \FaceDominance{} times that of any other face box. The same main face must meet both conditions in at least \MinFaceCoverage\% of the sampled frames. Speech detected by the Silero voice activity detector~\citep{silerovad} must cover at least
\MinSpeechRatio\% of the window.

\paragraph{Clip selection}
Within each video, selection aims to draw \PeakFraction\% of the clips from the candidate windows with the highest expressiveness scores.
The score sums within-video z-scores for facial motion, head motion, loudness variability, and pitch variability. The
other clips are drawn at random from the remaining windows, at least \MinGapS{}~s apart. Score-selected windows last
\PeakLenMin{} to \PeakLenMax{}~s and random windows last \RandomLenMin{} to \RandomLenMax{}~s. In shorter shots,
either type of window can be as short as \MinClipLen{}~s. Selection uses no emotion recognition model. VI-DFER contains \NumPeakClips{} score-selected clips and \NumRandomClips{} random clips.

\paragraph{Clip preparation}
Each clip pairs the face track of one main person with the scene audio of the same interval. The short side is at least
\FetchRes{} pixels for \PctShortSideSevenTwenty\% of the clips, and the median frame rate is \FpsMedian{} frames per
second.
MTCNN~\citep{zhang2016mtcnn} searches every frame for faces, and box overlap tracks them. We interpolate the main face box
in frames where MTCNN misses the face. For each frame, we make the box square, keep the box inside the frame, and
resize the crop to \FaceSize{} by \FaceSize{} pixels at JPEG quality \JpegQuality. The crop box of every frame and the five landmarks of every frame with a detection
allow users to reproduce aligned or wider crops. The audio is mono FLAC at \AudioRateKHz{}~kHz, with a
transcript from PhoWhisper-small~\citep{le2024phowhisper} and the \NumVoiceFeatures{} eGeMAPS~\citep{eyben2016egemaps}
acoustic features (pitch, loudness, spectral, and voice-quality statistics) from openSMILE~\citep{eyben2010opensmile}. Whisper-small~\citep{radford2023whisper} also scores whether the
speech is Vietnamese.

\paragraph{Exclusion criteria}
\label{sec:release}
VI-DFER includes every labeled clip that meets the criteria in \cref{tab:filters}, without
subsampling any class or imposing a count target. Several criteria use the model annotators and human gold sets, so exclusion follows labeling. On the full-resolution clip, MTCNN repeats the face conditions of the scan and must find the main face in at least \MinFaceCoverage\% of the frames. The median side of the main-face box, the square root of the box area, must be at least \MinFaceSide{} pixels at \FetchRes{}p. In at least \MinDominanceRatio\% of the frames with the main face, the main-face box must have at least \FaceDominance{} times the area of any other face box. Before labeling, near-duplicate removal across videos covers re-uploads, recaps, and repeat postings of the same scene. After labeling, face embeddings (\cref{sec:identity}) with a cosine similarity of at least \DupCosThreshold{} flag repeated footage under
another title. We inspect each flagged pair and keep the clip from the channel, or else the video, with more clips.
Before removal, \NumDropDupCrossFold{} of these pairs crossed benchmark folds.

\begin{table*}[!t]
\centering
\caption{Clip selection and exclusions. Each excluded labeled clip counts
under the first applicable reason, in the order shown. For a program posted
by several channels, the clips of the channel with the most clips are kept.}
\label{tab:filters}
\footnotesize
\setlength{\tabcolsep}{0pt}

\begin{minipage}[t]{.31\linewidth}
\begin{tabular*}{\linewidth}[t]{@{\extracolsep{\fill}}lr@{}}
\toprule
Clip set & Clips \\
\midrule
Cut from videos & \NumCut \\
Met face criteria & \NumFaceOk \\
Labeled & \NumLabelled \\
\textbf{In VI-DFER} & \textbf{\NumClips} \\
\bottomrule
\end{tabular*}

\par\smallskip\raggedright
Gold clips sampled before near-duplicate removal stay in the labeled set.
\end{minipage}\hfill
\begin{minipage}[t]{.65\linewidth}
\begin{tabular*}{\linewidth}[t]{@{\extracolsep{\fill}}lr@{}}
\toprule
First failed criterion & Excluded \\
\midrule
Gold clip failed the face criteria & \NumDropFaceCheck \\
Main face not a live person on camera & \NumDropNotLive \\
Foreign, dubbed, or voice-over scene & \NumDropForeign \\
Main person likely under \MinAge{} & \NumDropMinor \\
Annotator majority marked clip unusable & \NumDropHuman \\
Main face occluded (text-description review) & \NumDropOccluded \\
Same footage as another clip & \NumDropDupFootage \\
Program posted by several channels & \NumDropReupload \\
\midrule
\textbf{Total excluded} & \textbf{\NumDropTotal} \\
\bottomrule
\end{tabular*}
\end{minipage}
\end{table*}

GPT-6.1-terra, a model annotator, screens \LlmFrames{} frames and the transcript of each clip. The live-person criterion excludes still
images, drawings, animations, and faces covered throughout the clip. Human judgments override screen flags on gold clips. On the \NumTestGold{} gold test clips, screening
has a precision of \ScreenPrecision{} and a recall of \ScreenRecall\% for unusable clips, against the judgment of at
least two of the three annotators. Of the \ScreenResidualOf{} random-stratum test clips retained
by screening, the annotators judged \ScreenResidualN{} unusable (\ScreenResidualPct\%). The most common misses are
foreign films with burned-in Vietnamese subtitles, beauty filters, and crowded scenes.

\section{Annotation and label quality}
\label{sec:annotation}
\label{sec:label-quality}

The labels describe the emotion that observers perceive in the main person from the face and the scene audio, not an internal state of the person. The soft label of a clip is a class distribution from the available scores of \CountWord{\NumMachineAnnotators} model annotators, and its most probable class is the machine label. Most labels of VI-DFER are machine labels, because human labels cover only the gold sets. A threshold on the probability of the machine label flags clips for human review. On the gold test clips in VI-DFER, machine labels match the human majority for \AccSoft\% of clips overall, \PrecTierB\% at or above the threshold, and \PrecTierC\% below. The human annotators agree moderately on the test set (Fleiss' kappa of \KappaTest, \cref{sec:gold}).

\subsection{Label definitions}
\label{sec:labels}

The label set is the \CountWord{\NumClasses} classes of DFEW~\citep{jiang2020dfew} in the same order (happy, sad, neutral, angry,
surprise, disgust, fear), so the outputs of a model trained on DFEW apply to VI-DFER without remapping. The language-model prompts and the human annotation interface define each class by the same visible and audible cues. Drawing the brows together and moving the body back distinguish fear from surprise. A wrinkled nose indicates disgust, while lowered brows indicate anger. The definitions classify a polite smile while talking as neutral and laughter as happy.

Each clip has a soft label, a reliability tier (A, B, or C), a text description, and a hard label, the human majority if available and otherwise the machine label. Each clip also carries four uncertainty measures. The first two are normalized soft-label entropy and the share of model annotators whose top class matches the hard label. The other two are the number of language models that flag the clip as uncertain and the Jensen--Shannon divergence between the face-only and voice-only annotators. Clips of tier A also carry the
individual human answers and a difficulty level. For tier A, the hard label is the human majority, so the human answers, the difficulty level, and the share of model annotators matching the hard label derive from human labels. These fields are not meant as inputs to a recognizer at test time.

\subsection{Human gold sets}
\label{sec:gold}
\label{sec:human-agreement}
Two gold sets carry human labels. The dev set fits the reliability weights, temperature, and review threshold on its \NumDevMajority{} clips with a human majority (\cref{tab:goldflow}), and the test set evaluates the labels. The \CountWord{\NumHumanAnnotators} annotators, all students and native speakers of Vietnamese, labeled both gold sets independently in a web interface, from clips with sound and without seeing model labels. Each annotator received the clips in a separate random order and was asked not to discuss clips or search for their sources. A written guide asks for the emotion of the person with the largest and clearest face, judged from the face, voice, and speech. When face and voice disagree, the face takes priority. For each clip, an annotator chose a single class or marked the clip as unusable. Reasons for an unusable answer include no clear main face, a person who may be under \MinAge, speech that is not Vietnamese or is dubbed, and broken video or audio. A clip has a majority label if at least two of the three annotators chose the same emotion class. An \emph{unusable} answer counts as one of the three answers but adds to no class. The human vote distribution of a clip is the share of its emotion votes in each class, with unusable answers left out. Two matching emotion votes and one unusable answer therefore give that class the whole share.

The gold test set has two strata. The random stratum samples clips in proportion to source groups, without model scores. The enriched stratum uses HSEmotion~\citep{savchenko2021hsemotion} and emotion2vec+~\citep{ma2024emotion2vec} scores to select \NumTestEnrichPerClass{} clips for each of \CountWord{\NumEnrichClasses} classes (sad, angry, surprise, disgust, and fear). Enrichment may favor these models' per-class results on the selected clips. Both test strata predate the earliest retained language-model response.

The gold dev and test sets share \NumDevTestSharedVideos{} source videos but no clips, and the fitting clips share \NumDevTestSharedChannels{} channels with the test clips in VI-DFER (\cref{tab:goldflow}).

\begin{table*}[!t]
\centering
\footnotesize
\caption{Gold sets. Upper part: clip counts; the random stratum is part of the test set. Lower part: test clips in VI-DFER with a human majority, by whether their channel appears among the \NumDevMajority{} dev clips used for fitting.}
\label{tab:goldflow}
\begin{tabular}{@{}lrrr@{}}
\toprule
Gold set & Drawn & With majority & \shortstack[r]{In VI-DFER,\\ with majority} \\
\midrule
Dev & \NumDevGold & \NumDevMajority & \NumDevInRelease \\
Test & \NumTestGold & \NumTestMajority & \NumTestInRelease \\
\quad Random stratum & \NumTestRandom & \NumTestRandomMajority & \NumTestRandomInRelease \\
\midrule
Test clips by channel & Channels & Clips & Soft-label accuracy (\%) \\
\midrule
Channel absent from fitting set & \NumTestNewChannels & \NumTestNewChannelClips & \AccSoftNewChannels \\
Channel in fitting set & \NumDevTestSharedChannels & \NumTestSharedChannelClips & \AccSoftSharedChannels \\
\bottomrule
\end{tabular}
\end{table*}

The three annotators agree moderately. Fleiss' kappa~\citep{fleiss1971kappa}, which is 0 at chance agreement and 1 at full agreement, is \KappaTest{} on the \NumTestAllThree{} test clips for which every annotator assigned a class and \KappaDev{} on the \NumDevAllThree{} corresponding dev clips. Per-class Fleiss' kappa on the test set ranges from \KappaClassMin{} for fear to \KappaClassMax{} for happy. Pairwise Cohen's kappa~\citep{cohen1960kappa} ranges from \CohenTestMin{} to \CohenTestMax{} on the test set. When two annotators agree on a test clip, the third chooses the same class in \HumanVsPairMin{} to \HumanVsPairMax\% of cases, depending on the pair.

\subsection{Model annotators}
\label{sec:annotators}
\label{sec:annotation-protocol}

\begin{table*}[!t]
  \centering
  \caption{Models used to build the labels. Top: reliability weights $\mathrm{CS}_a(c)$ (\cref{eq:cs}) of the \CountWord{\NumMachineAnnotators} annotators, fitted on the gold dev set; \CsChance{} is the chance level, and bold marks each class maximum. Bottom: description and speech models; both description steps also return a class.}
  \label{tab:models}
  \scriptsize
  \setlength{\tabcolsep}{1pt}
  \begin{tabular*}{\linewidth}{@{\extracolsep{\fill}}l*{7}{c}@{}}
    \toprule
    Annotator \emph{(input)} & Happy & Sad & Neutral & Angry & Surprise & Disgust & Fear \\
    \midrule
    GPT-6.1-terra \emph{(frames, transcript)} & \textbf{\CsGptHappy} & \textbf{\CsGptSad} & \textbf{\CsGptNeutral} & \textbf{\CsGptAngry} & \textbf{\CsGptSurprise} & \textbf{\CsGptDisgust} & \CsGptFear \\
    Claude Sonnet 5.5 \emph{(frames, transcript)} & \CsSonnetHappy & \CsSonnetSad & \CsSonnetNeutral & \CsSonnetAngry & \CsSonnetSurprise & \CsSonnetDisgust & \textbf{\CsSonnetFear} \\
    HSEmotion \texttt{enet\_b2\_8} \emph{(face crops)} & \CsHseHappy & \CsHseSad & \CsHseNeutral & \CsHseAngry & \CsHseSurprise & \CsHseDisgust & \CsHseFear \\
    emotion2vec+ large \emph{(audio)} & \CsEvecHappy & \textbf{\CsEvecSad} & \CsEvecNeutral & \CsEvecAngry & \CsEvecSurprise & \CsEvecDisgust & \CsEvecFear \\
    LibreFace 0.2.0 \emph{(action units)} & \CsLibreHappy & \CsLibreSad & \CsLibreNeutral & \CsLibreAngry & \CsLibreSurprise & \CsLibreDisgust & \CsLibreFear \\
    \bottomrule
  \end{tabular*}

  \medskip
  \begin{tabular*}{\linewidth}{@{\extracolsep{\fill}}lll@{}}
    \toprule
    Other model & Input & Output \\
    \midrule
    \multicolumn{3}{@{}l}{\emph{Text description}} \\
    Step 1: gpt-audio-1.5 & audio, transcript & audio description \\
    Step 2: GPT-6.1-terra & frames, transcript, step 1 output, voice measures & description fields \\
    \addlinespace
    \multicolumn{3}{@{}l}{\emph{Speech}} \\
    PhoWhisper-small & audio & Vietnamese transcript \\
    Whisper-small & audio & spoken language \\
    \bottomrule
  \end{tabular*}
\end{table*}

The \CountWord{\NumLlmAnnotators} multimodal large language models, GPT-6.1-terra and Claude Sonnet 5.5, label each clip from the transcript and \LlmFrames{} frames spread across the clip, with a long side of \LlmFrameSide{} pixels (\cref{tab:models}). GPT-6.1-terra uses reasoning effort \emph{\LlmReasoningEffort} and image detail \emph{\LlmImageDetail}. The prompt gives the class definitions and asks for a sentence describing visible behavior and speech without emotion words. Following AffectNet+~\citep{fard2024affectnetplus}, the prompt then asks for independent class scores from zero to one, so a clip can express a combination of two emotions. Each language model also flags clips of uncertain class and estimates the age group of the main person. The prompt permutes the class order for each clip and omits the video title, channel, and search keywords.

With the same prompt and settings, repeated GPT-6.1-terra calls on the \NumLlmRetest{} clips from both gold sets give the same top class for \LlmRetestSameTop\% of clips (Cohen's kappa of \LlmRetestKappa). The mean absolute change in a class score is \LlmRetestMeanAbsDiff.

The \CountWord{\NumOpenAnnotators} open-source models provide face-only or voice-only scores. HSEmotion~\citep{savchenko2021hsemotion} uses face crops and emotion2vec+~\citep{ma2024emotion2vec} uses audio. We match facial action units from LibreFace~\citep{chang2024libreface} to the emotional facial action coding system (EMFACS) prototypes used by AffectNet+. We drop classes without a counterpart (contempt and the \emph{other} and \emph{unknown} outputs of emotion2vec+) and renormalize the remaining scores. Only emotion2vec+ uses audio directly, so vocal cues contribute to the labels mainly through emotion2vec+ and the transcript. We evaluate audio-visual recognizers and use none as an annotator. The face-only and voice-only annotators are the same types of models as the visual and audio baselines, which may slightly favor those baselines. LibreFace found no facial landmarks of its own and returned no score for \NumNoLibreRelease{} clips in VI-DFER, including a single gold test clip. The soft label uses the available scores. For that test clip, we use uniform class probabilities when scoring LibreFace alone.

\subsection{Soft label}
\label{sec:softlabel}
The soft label follows AffectNet+~\citep{fard2024affectnetplus}. Each annotator's score for a class is scaled by how reliably that annotator predicts the class on the gold dev set, and a temperature then sharpens or flattens the combined distribution. On the gold dev set, we use annotator $a$'s top class as its prediction. Its one-versus-rest reliability weight for class $c$ is
\begin{equation}
  \mathrm{CS}_a(c) = \frac{1}{2}\left(\frac{\mathrm{TP}_{a,c}}{\mathrm{TP}_{a,c}+\mathrm{FP}_{a,c}}
    + \frac{\mathrm{TN}_{a,c}}{\mathrm{TN}_{a,c}+\mathrm{FN}_{a,c}}\right),
  \label{eq:cs}
\end{equation}
with one-versus-rest counts against the majority labels of dev clips. The weight $\mathrm{CS}_a(c)$ averages precision and negative predictive value for $a$ and $c$. We assign zero to any ratio with a denominator of zero. For a clip and class $c$, we average over the annotators $\mathcal{A}$ that scored the clip,
\begin{equation}
  s(c) = \frac{1}{|\mathcal{A}|}\sum_{a \in \mathcal{A}} \mathrm{CS}_a(c)\, P_a(c),
  \qquad
  p(c) = \frac{s(c)^{1/T}}{\sum_{k} s(k)^{1/T}},
  \label{eq:soft}
\end{equation}
with $P_a(c)$ denoting the score of annotator $a$. We fit the temperature $T$~\citep{guo2017calibration} on the \NumDevMajority{} gold dev clips with a majority label. Minimizing the mean cross-entropy (CE) against their human vote distributions gives $T = \TempSoft$, and a temperature below one sharpens the distribution. The machine label $\hat{y}=\arg\max_c p(c)$ is the most probable class, and $\hat{p}=\max_c p(c)$ is its probability. The fitted reliability weights (\cref{tab:models}) give HSEmotion more weight than emotion2vec+ for happy, neutral, angry, and fear, although emotion2vec+ is more accurate on the test set. With \NumDevMajority{} dev clips, the weights for rare classes are noisy. VI-DFER also includes the alternative Dawid--Skene posterior~\citep{dawid1979em}, a latent-class model that estimates the confusion matrix of each annotator without human labels. The posterior treats the two language models as one source because both receive the same input. The posterior is fitted to the machine outputs of all \NumLabelled{} labeled clips, including the test clips, without human votes, and has a separate temperature fitted on the gold dev set. The soft label in VI-DFER uses reliability weights fitted on the gold dev set alone.

\paragraph{Accuracy against the human majority}
\label{sec:machine-vs-human}
\begin{table*}[!t]
  \centering
  \caption{Machine labels against human majorities on the \NumTestInRelease{} gold test clips in VI-DFER. Top: single annotators; middle: VI-DFER labels; bottom: alternatives fitted on the gold dev set. \emph{Errors left}: random-stratum errors in each row after reviewing its \NumRandomTierC{} clips with the lowest $\hat{p}$. Dashes: not evaluated. Temperature changes no label.}
  \label{tab:annotators}
  \footnotesize
  \setlength{\tabcolsep}{4pt}
  \begin{tabular}{@{}lcccc@{}}
    \toprule
    Labels & Accuracy (\%) & Macro-F1 (\%) & UAR (\%) & Errors left \\
    \midrule
    GPT-6.1-terra            & \AccGpt{}       & \FOneGpt{}       & \UarGpt{} & \NumRandomErrLeftGpt \\
    Claude Sonnet 5.5        & \AccSonnet{} & \FOneSonnet{} & \UarSonnet{} & -- \\
    HSEmotion                & \AccHse{}       & \FOneHse{}       & \UarHse{} & -- \\
    emotion2vec+             & \AccEvec{}     & \FOneEvec{}     & \UarEvec{} & -- \\
    LibreFace (action units) & \AccLibre{}   & \FOneLibre{}   & \UarLibre{} & -- \\
    \midrule
    Soft label & \AccSoft{}  & \FOneSoft{}     & \UarSoft{} & \NumRandomErrAccepted \\
    Dawid--Skene posterior   & \AccDs{}         & \FOneDs{}         & \UarDs{} & -- \\
    Text-description conclusion & \AccText{}  & \FOneText{}     & \UarText{} & -- \\
    \midrule
    Plurality vote           & \CtrlVoteAcc  & \CtrlVoteFOne  & \CtrlVoteUar  & \CtrlVoteLeft \\
    Unweighted mean          & \CtrlEqualAcc & \CtrlEqualFOne & \CtrlEqualUar & \CtrlEqualLeft \\
    Face and voice models only & \CtrlSpecAcc & \CtrlSpecFOne & \CtrlSpecUar  & \CtrlSpecLeft \\
    Language models only     & \CtrlPairAcc  & \CtrlPairFOne  & \CtrlPairUar  & \CtrlPairLeft \\
    Without temperature scaling & \CtrlTOneAcc  & \CtrlTOneFOne  & \CtrlTOneUar  & \CtrlTOneLeft \\
    Without HSEmotion        & \CtrlNoFaceAcc  & \CtrlNoFaceFOne  & \CtrlNoFaceUar  & \CtrlNoFaceLeft \\
    Without emotion2vec+     & \CtrlNoVoiceAcc & \CtrlNoVoiceFOne & \CtrlNoVoiceUar & \CtrlNoVoiceLeft \\
    Without LibreFace        & \CtrlNoAuAcc    & \CtrlNoAuFOne    & \CtrlNoAuUar    & \CtrlNoAuLeft \\
    Without GPT-6.1-terra    & \CtrlNoGptAcc   & \CtrlNoGptFOne   & \CtrlNoGptUar   & \CtrlNoGptLeft \\
    Without Claude Sonnet 5.5 & \CtrlNoSonnetAcc & \CtrlNoSonnetFOne & \CtrlNoSonnetUar & \CtrlNoSonnetLeft \\
    \bottomrule
  \end{tabular}
\end{table*}

Unless stated otherwise, machine labels are compared with the human majority on gold test clips in VI-DFER (\cref{tab:annotators}). Soft-label accuracy is \AccSoftAllMajority\% on all \NumTestMajority{} test clips with a majority and \AccSoft\% on the \NumTestInRelease{} clips in VI-DFER, and accuracy is higher on channels absent from the fitting set (\cref{tab:goldflow}). The language models are the most accurate individual annotators. Compared with GPT-6.1-terra, the soft label has higher accuracy and unweighted average recall (UAR). The difference in macro-averaged F1 (macro-F1) is \DiffFOneSoftGpt{} points. The random-stratum accuracy gain is \DiffAccSoftGptRandom{} points. On VI-DFER gold test clips with a majority, the Dawid--Skene posterior is less accurate than the soft label. The posterior also has higher CE against human votes (\NllDs{} versus \NllSoft) and higher Jensen--Shannon divergence~\citep{baan2022calibration} (\JsdDs{} versus \JsdSoft). Its expected calibration error (ECE)~\citep{naeini2015ece}, computed against the human majority, is higher (\EceDs{} versus \EceSoft).

The other combinations are fitted on the gold dev set in the same way as the soft label. The plurality vote, the unweighted mean, and the face-only and voice-only models alone are less accurate than the soft label. Omitting either language model lowers accuracy by \CtrlNoSonnetDrop{} to \CtrlNoGptDrop{} points. Using only the language models or omitting the voice model raises accuracy but leaves more errors than the soft label after \NumRandomTierC{} random-stratum reviews. The unweighted mean leaves fewer errors. Temperature scaling changes no label but lowers CE against the human vote distributions from \VoteCeAllTOne{} to \VoteCeAllSoft{} over all \NumTestWithVotes{} test clips in VI-DFER with emotion votes. CE rises from \VoteCeNoMajTOne{} to \VoteCeNoMajSoft{} on the \NumTestNoMajVotes{} of these clips without a majority. ECE against the human majority falls from \CtrlTOneEce{} to \EceSoft. Our choice of the final combination draws on gold test comparisons with stacked regression, temperature scaling with class-specific biases, and the two language models alone.

\paragraph{Neutral}
\label{sec:neutral}
The machine labels over-use neutral. On the random stratum, people chose neutral for \NeutralHumanRandom\% of the clips
and the soft label for \NeutralMachineRandom\%. The mean score of the two language models ranks neutral first for \NumLlmNeutralOnHappy{} of the \NumHumanHappyTest{} test clips that people label happy. The same holds for \NumLlmNeutralOnAngry{} of the \NumHumanAngryTest{} clips they label angry. The share of neutral in VI-DFER (\PctNeutral\%) is therefore
likely higher than human annotators would assign.

\subsection{Tiers and review routing}
\label{sec:tiers}
Tier A holds the clips with a human majority label, which replaces the machine label. Among clips outside tier A, tier B contains those whose $\hat{p}$ is at least the threshold $\tau=\TauB{}$, and tier C contains the others. The threshold is the smallest value that retains at least \MinThresholdDev{} gold dev clips with a majority and gives a machine-label precision of at least \TauPrecisionTarget{} on them. All classes share this threshold because the gold dev set has too few rare-class majorities for separate thresholds. Following AffectNet+, a tier A clip is \emph{easy} if the human label ranks first in its soft label. A second or third rank makes the clip \emph{challenging}, and ranks below third make the clip \emph{difficult}. The respective counts are \NumDifficultyEasy, \NumDifficultyChallenging{}, and \NumDifficultyDifficult{} clips.

Human annotation covers only the gold sets. The \NumTierC{} tier C clips retain their machine labels and are flagged for human review. The \NumDevMajority{} dev clips include only \NumDevSad{} sad and \NumDevSurprise{} surprise clips, and \NumCsSparse{} of the \NumCsCells{} annotator and class reliability weights rest on fewer than \CsSparseMinClips{} clips predicted as that class.

\paragraph{Reliability of the tiers}
\label{sec:tier-quality}
Gold clips with a human majority belong to tier A, so the precision of tiers B and C is estimated from the machine labels that gold test clips would keep without human labels. On the gold test set, machine labels agree with the human majority for \PrecTierB\% of the \NumTestTierB{} clips at or above $\tau$. Agreement is \PrecTierC\% for the \NumTestTierC{} clips below $\tau$. On the random stratum, machine-label accuracy is \AccRandom\%. Tiers A and B contain \NumTierAB{} clips (\PctTierAB\% of VI-DFER), including only \NumFearAB{} fear, \NumSurpriseAB{} surprise, and \NumDisgustAB{} disgust clips. The soft label recognizes these classes least well. F1 is \FOneSoftFear\% for fear, \FOneSoftDisgust\% for disgust, and \FOneSoftSurprise\% for surprise, compared with \FOneSoftCommonMin{} to \FOneSoftCommonMax\% for the other four classes.

\begin{figure*}[!t]
  \centering
  \includegraphics[width=0.8\textwidth]{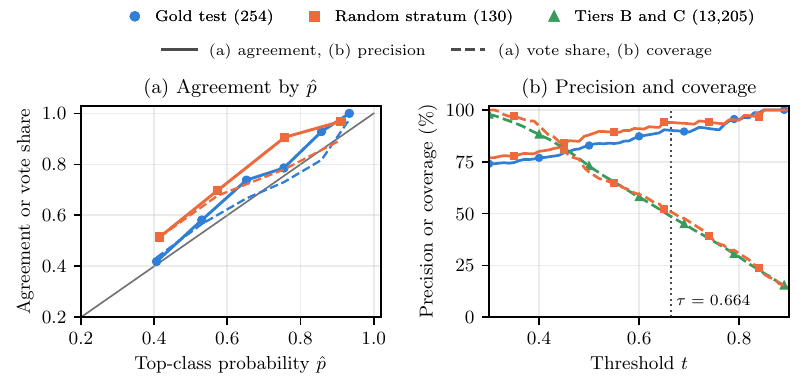}
  \caption{Machine labels on gold test clips. (a) Agreement with the majority (solid) and human vote share of the machine label (dashed) per equal-count bin of $\hat{p}$; diagonal: agreement equals $\hat{p}$. (b) Precision for $\hat{p}\geq t$, and coverage, the share of tier B and C or random-stratum clips with $\hat{p}\geq t$.}
  \label{fig:labelquality}
\end{figure*}

Agreement with the human majority increases with $\hat{p}$ and equals or exceeds $\hat{p}$ in every bin (\cref{fig:labelquality}a). The temperature fits the share of votes for each class, which is usually lower than agreement with the majority (dashed lines). The probability $\hat{p}$ therefore understates agreement with the majority, particularly on the random stratum. A higher threshold generally keeps fewer machine labels at a higher observed precision (\cref{fig:labelquality}b). Precision is shown only where at least \MinCurveClips{} clips meet the threshold. In VI-DFER, \PctMachineAtTauT\% of the machine-labeled clips have $\hat{p}$ at or above $\tau$.

\paragraph{Review routing}
\label{sec:routing}
Among random-stratum gold test clips in VI-DFER with a majority, machine-label accuracy is \PrecTierBRandom\% at or above $\tau$ and \PrecTierCRandom\% below. The flagged clips contain \NumRandomErrInReview{} of the \NumRandomErr{} errors (\cref{tab:ranking}). The rule accepts \NumRandomNoMajAccepted{} of the \NumRandomReleasedNoMaj{} random-stratum clips in VI-DFER without a majority. Across that whole group, machine labels match \PctRandomNoMajVoteMatch\% of emotion votes.

At \NumRandomTierC{} reviews, ranking by the $\hat{p}$ of the soft label finds more soft-label errors than ranking by the raw GPT-6.1-terra score and more than expected from random selection. Ranking by the unweighted mean finds the most at that budget, but labels from the unweighted mean contain \NumExtraEqualErrors{} more errors than the soft label. The soft label and GPT-6.1-terra each have fewer errors left under the soft-label ranking than under the raw GPT-6.1-terra score (\cref{tab:ranking}, lower part).

\begin{table*}[!t]
\centering
\footnotesize
\caption{Errors found among \NumRandomErr{} soft-label machine errors on \NumTestRandomInRelease{} random-stratum clips with a majority. Review starts with the least certain clips of each ranking. Differences subtract each row from the soft-label ranking at \NumRandomTierC{} reviews. Lower part: rows, ranking used for review; columns, labels kept for the other clips.}
\label{tab:ranking}
\setlength{\tabcolsep}{5pt}
\begin{tabular}[t]{@{}lrrrr@{}}
\toprule
& \multicolumn{3}{c}{Clips reviewed} & \\
\cmidrule(lr){2-4}
Ranking & \RankBudgetLow & \RankBudgetMid & \NumRandomTierC & Difference \\
\midrule
Soft label (VI-DFER) & \RankReleaseLow & \RankReleaseMid & \NumRandomErrInReview & -- \\
Unweighted mean & \RankEqualLow & \RankEqualMid & \RankEqualFound & \DiffFoundFusionEqual \\
Without temperature scaling & \RankTOneLow & \RankTOneMid & \RankTOneFound & \DiffFoundFusionTOne \\
Soft-label entropy & \RankEntropyLow & \RankEntropyMid & \RankEntropyFull & \DiffFoundFusionEntropy \\
GPT-6.1-terra, raw score & \RankGptLow & \RankGptMid & \NumRandomErrGptOrder & \DiffFoundFusionGpt \\
Claude Sonnet 5.5, raw score & \RankSonnetLow & \RankSonnetMid & \RankSonnetFull & \DiffFoundFusionSonnet \\
Random (expected) & \RankRandomLow & \RankRandomMid & \NumRandomErrRandomReview & \DiffFoundFusionRandom \\
\bottomrule
\end{tabular}

\medskip

\begin{tabular}[t]{@{}lrr@{}}
\toprule
& \multicolumn{2}{c}{Errors left in labels from} \\
\cmidrule(l){2-3}
Ranking (\NumRandomTierC{} reviews) & Soft label & GPT-6.1-terra \\
\midrule
Soft label & \NumRandomErrAccepted & \NumRandomErrLeftGptLabel \\
GPT-6.1-terra & \NumRandomErrLeftGptOrder & \NumRandomErrLeftGpt \\
\bottomrule
\end{tabular}
\end{table*}

\subsection{Text descriptions}
\label{sec:text}
\label{sec:text-quality}
Following EMER~\citep{lian2023emer}, OV-MER~\citep{lian2024ovmer}, and MER-Caption~\citep{lian2025affectgpt}, we give each clip a Vietnamese text description with five fields. The first three fields describe the main person's facial cues, the vocal cues in the clip, and the emotional content of the speech. The fourth explains the perceived emotion and the cues that support the conclusion, and the fifth lists one to \CountWord{\TextWordsMax} open-vocabulary emotion words. The face and voice fields contain no emotion words, so they record
observations and leave the conclusion to the explanation.

From \ApiAudioKHz{}~kHz audio and the transcript, gpt-audio-1.5 describes pitch, loudness, rate, voice quality, sounds such as laughter or music, and the number of speakers. The model also names the class that these inputs suggest. GPT-6.1-terra has no audio input. GPT-6.1-terra writes the five fields from \LlmFrames{} frames, the transcript, the audio description, and \NumVoiceMeasures{} voice measures, and names the class matching its explanation. The voice measures express transcript-based speaking rate and eGeMAPS loudness and pitch range as verbal levels based on quartiles over the clips with descriptions. The measures are omitted for the \NumNoVoiceMeasure{} clips with fewer than \MinVoicedForMeasure\% voiced frames. On the \TwoStepN{} gold clips in VI-DFER with a human majority from both sets, the accuracy of the named class is \TwoStepAccWith\% both with and without the audio description. The audio description raises UAR from \TwoStepUarWithout\% to \TwoStepUarWith\%, mainly through fear and angry.

Following OV-MER~\citep{lian2024ovmer}, we omit the clip's class label from the prompt. Models tend to explain a label given in the prompt even if the label is wrong. The soft label does not use the class named by the description model. The named class agrees with the human majority on \AccText\% of gold test clips, higher than the accuracy of the soft label and of any single annotator (\cref{tab:annotators}). The accuracy difference, soft label minus named class, is \DiffAccSoftText{} points. Across all clips, the named class agrees with the hard label for \TextAgree\% of clips, \TextAgreeTierB\% in tier B, and \TextAgreeTierC\% in tier C. From the audio and the transcript alone, gpt-audio-1.5 names the class of the human majority for \AccVoiceOnly\% of the gold test clips.

\paragraph{Human ratings}
Among gold test clips with descriptions and a majority label, the sample includes every eligible disgust, fear, and surprise clip and other classes in proportion to their counts. Raters saw the clip and description without a class label and rated each field correct, partly correct, or incorrect. Face cues had the most clips rated correct and speech content the fewest (\cref{tab:textcheck}). In some clips with garbled transcripts, listeners understood speech that the description called unclear. Fleiss' kappa estimates chance agreement from the overall share of each rating. When nearly all ratings are correct, kappa therefore falls near zero despite high agreement~\citep{feinstein1990kappa}, whereas Gwet's AC1 remains high.

\begin{table}[!htbp]
\centering
\footnotesize
\caption{Ratings of the text descriptions of \NumTextCheck{} gold test clips in VI-DFER. The other \NumDropOccluded{} of the \NumTextCheckSelected{} selected clips have an occluded main face (\cref{tab:filters}). Percentages count clips whose field a majority or all of the \CountWord{\NumTextCheckers} raters judged correct. AC1 denotes Gwet's first-order agreement coefficient~\citep{gwet2008ac1}.}
\label{tab:textcheck}
\begin{tabular}{@{}lrrrr@{}}
\toprule
& \multicolumn{2}{c}{Rated correct (\%)} & \multicolumn{2}{c}{Agreement} \\
\cmidrule(lr){2-3}\cmidrule(l){4-5}
Field & Majority & All & Fleiss' $\kappa$ & Gwet's AC1 \\
\midrule
Face cues      & \TextOkFace & \TextAllOkFace & \TextFleissFace & \TextAcOneFace \\
Vocal cues     & \TextOkVoice & \TextAllOkVoice & \TextFleissVoice & \TextAcOneVoice \\
Speech content & \TextOkSpeech & \TextAllOkSpeech & \TextFleissSpeech & \TextAcOneSpeech \\
Explanation    & \TextOkExplanation & \TextAllOkExplanation & \TextFleissExplanation & \TextAcOneExplanation \\
Emotion words  & \TextOkWords & \TextAllOkWords & \TextFleissWords & \TextAcOneWords \\
\bottomrule
\end{tabular}
\end{table}

\section{Dataset characterization}
\label{sec:characterisation}

\subsection{Classes and tiers}
\label{sec:classes}

Neutral (\PctNeutral\%) and happy (\PctHappy\%) are the largest classes in VI-DFER. Surprise (\PctSurprise\%), disgust (\PctDisgust\%), and fear (\PctFear\%) are the smallest. Most clips in each rare class belong to tier C, and most tier B clips are neutral or happy (\cref{tab:stats}).

\begin{table*}[!t]
  \centering
  \caption{Class cues and clip counts by tier, in DFEW~\citep{jiang2020dfew} class order. Tier A has human majority labels. Outside tier A, tier B has $\hat{p}\geq\TauB$, and tier C contains the rest.}
  \label{tab:stats}
  \footnotesize
  \setlength{\tabcolsep}{3pt}
  \begin{tabular}{@{}l>{\raggedright\arraybackslash}p{0.52\linewidth}rrrr@{}}
    \toprule
    Class & Cues & Clips & Tier A & Tier B & Tier C \\
    \midrule
    Happy    & Smiling or laughing, mouth corners up, cheeks raised, lively voice & \NumHappy & \NumHappyTierA & \NumHappyTierB & \NumHappyTierC \\
    Sad      & Crying or holding back tears, drooping eyes, mouth corners down, low or choked voice & \NumSad & \NumSadTierA & \NumSadTierB & \NumSadTierC \\
    Neutral  & No clear emotion, relaxed face, talking normally & \NumNeutral & \NumNeutralTierA & \NumNeutralTierB & \NumNeutralTierC \\
    Angry    & Frowning, glaring, clenched teeth, shouting, harsh voice & \NumAngry & \NumAngryTierA & \NumAngryTierB & \NumAngryTierC \\
    Surprise & Eyes wide, brows raised, mouth open, exclaiming & \NumSurprise & \NumSurpriseTierA & \NumSurpriseTierB & \NumSurpriseTierC \\
    Disgust  & Nose wrinkled, upper lip raised, grimacing, turning away, gagging & \NumDisgust & \NumDisgustTierA & \NumDisgustTierB & \NumDisgustTierC \\
    Fear     & Panicked or startled, eyes wide, screaming, backing away, trembling voice & \NumFear & \NumFearTierA & \NumFearTierB & \NumFearTierC \\
    \midrule
    Total    & & \NumClips & \NumTierA & \NumTierB & \NumTierC \\
    \bottomrule
  \end{tabular}
\end{table*}

\begin{figure*}[!t]
  \centering
  \includegraphics[width=0.8\textwidth]{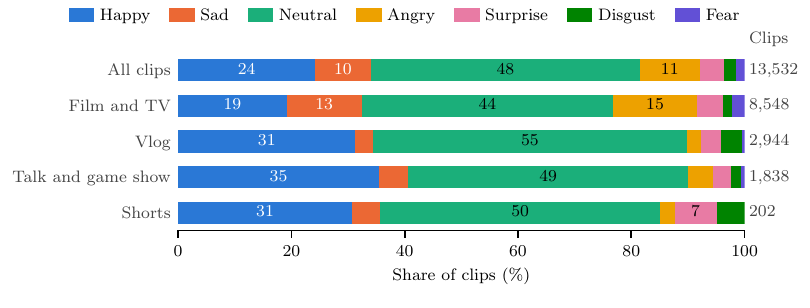}
  \caption{Class shares (\%) in VI-DFER and within each source type. Shares below \MinPrintedShare\% appear without numeric labels. The right column gives the number of clips.}
  \label{fig:classes}
\end{figure*}

Film and television contribute \PctFilmTv\% of all clips but \PctFilmSadAngryFearMin--\PctFilmSadAngryFearMax\% of the clips in each of the sad, angry, and fear classes. Neutral and happy dominate vlogs, talk and game shows, and Shorts (\cref{fig:classes}).

\subsection{Label confidence}
\label{sec:confidence}

Across clips, the median $\hat{p}$ is \PTopMedian{}, and the median normalized entropy, 0 for a one-hot label and 1 for a uniform label, is \EntropyMedian{}. Among the model annotators that scored a clip, more than half choose the hard label for \PctAgreeMajority\% of clips, and all choose that label for \PctAgreeAll\%. For \PctLlmUncertain\% of clips, at least one language model flags its own answer as uncertain. Among clips with face-only and voice-only scores, the median Jensen--Shannon divergence between the mean face-only distribution and the voice-only distribution is \VaJsdMedian{}~bit, on a scale from 0 for identical distributions to 1~bit. In tier A, the hard label is the human majority, whereas in tiers B and C, the hard label comes from the same model scores.

\subsection{Faces and audio}
\label{sec:faces}
\label{sec:audio}

\Cref{tab:quality} summarizes face size, head turn, voicing, and speaking rate. Face height is the median height of the detected main-face boxes before cropping. For each main-face detection, the head-turn ratio divides the absolute nose offset from the midpoint of the eyes along the eye line by the distance between the eyes. Larger ratios indicate a face turned further to the side, and each clip contributes its median ratio. MTCNN finds the main face in every frame of \PctFaceAllFrames\% of clips, and interpolated boxes cover the missed frames of the other clips.

The text descriptions indicate that the voice may belong to someone other than the main person in \PctOtherVoice\% of clips, for example when the person shown is listening. The descriptions report no clear speech for \NumNoClearSpeech{} clips.

\begin{table*}[!t]
\centering
\footnotesize
\caption{Face and audio measures of the clips in VI-DFER, with the share of clips beyond each cutoff. Cutoffs mark faces smaller than the C3D input side, strong head turns, and too few voiced frames for eGeMAPS voice measures. Speaking rate counts transcript syllables per second. Dashes: no cutoff.}
\label{tab:quality}
\begin{tabular}{@{}lrrr@{}}
\toprule
Measure & Median & Cutoff & Clips beyond cutoff (\%) \\
\midrule
Face height (pixels) & \FacePxMedian & $<\SmallFaceThreshold$ & \PctFaceLtOneTwelve \\
Head-turn ratio & \YawOffsetMedian & $>\YawStrongThreshold$ & \PctYawOffsetGtForty \\
Voiced frames, eGeMAPS (\%) & \VoicedMedian & $<\MinVoicedForMeasure$ & \PctNoVoiceMeasure \\
Speaking rate (syllables per second) & \SpeechRateMedian & -- & -- \\
\bottomrule
\end{tabular}
\end{table*}

\subsection{People shared between folds}
\label{sec:identity}

The folds keep channels apart, but an actor or a host can appear on several channels. To estimate how often people recur across folds, ArcFace~\citep{deng2019arcface} embeds the main face in \IdentityFrames{} aligned frames per clip with a ResNet-50 encoder trained on WebFace600K~\citep{zhu2021webface}. Each clip embedding is the normalized mean of the frame embeddings. A test clip has a likely training face match when its cosine similarity to any training clip from another fold reaches a threshold. Across the test folds, \PctSamePersonTrainSix\% of the clips have a match at \CosSix{} and \PctSamePersonTrainEight\% at \CosEight{}. Higher thresholds give fewer but more certain matches. At \CosSix{}, the share is \PctSamePersonTrainSixFilm\% for film and television, \PctSamePersonTrainSixTalk\% for talk and game shows, and \PctSamePersonTrainSixVlog\% for vlogs. Channels connected by likely face matches form groups. The largest group contains \PctLargestPersonBlockSix\% of the clips at \CosSix{} and \PctLargestPersonBlockEight\% at \CosEight{}. At either threshold, keeping each group together would preclude \CountWord{\NumFolds} balanced folds.

\section{Benchmark}
\label{sec:benchmark}

\subsection{Evaluation protocol}
\label{sec:protocol}

As in DFEW~\citep{jiang2020dfew} and MAFW~\citep{liu2022mafw}, VI-DFER uses \CountWord{\NumFolds} folds. Each clip belongs to a single test fold, with the other folds used for training. Stratified group $k$-fold splitting by YouTube channel (seed \Seed) balances class shares. VI-DFER excludes cross-channel program re-uploads (\cref{tab:filters}), so training and test parts share no channels, videos, or programs. People can appear in both. Fold sizes range from \FoldSizeMin{} to \FoldSizeMax{} clips, and class shares differ by at most \FoldClassSpreadPP{} percentage points between folds.

Three evaluation sets differ in clips and reference labels. Each full test fold is scored against hard labels, the human majority in tier A and the machine label elsewhere. The A+B test set of each fold holds only its tier A and B clips. UAR averages recall over the \CountWord{\NumClasses} classes, and WAR equals accuracy, as in DFEW and MAFW. Full-test and A+B scores of the baselines and their variants are means and standard deviations over the folds. Each A+B test set has \FoldABSizeMin{} to \FoldABSizeMax{} clips but only \FearABPerFoldMin{} to \FearABPerFoldMax{} fear clips, so fear recall on A+B is unstable. Each of the \NumTestInRelease{} gold test clips in VI-DFER with a human majority, all in tier A, receives a prediction from the model of its test fold. Gold UAR pools these predictions and scores them against human majorities. The gold test clips include \NumTestRandomInRelease{} random-stratum clips and enriched clips of rare classes (\cref{sec:gold}). Hard labels outside tier A come from the soft label, so methods trained on soft labels should also be scored against human majorities on gold test clips. Reports on VI-DFER should give full-test UAR and WAR, A+B UAR, and gold UAR, and VI-DFER lists the fold of each clip.

Hyperparameter selection uses a validation split of whole training channels with about \ValFraction\% of the training clips. The C3D learning rate comes from the validation split of the first fold and applies to every fold, although that split includes clips in other folds' test sets. All folds share annotation weights fitted on the gold dev set, so a held-out channel can contribute gold dev votes to those weights.

\subsection{Baselines and results}
\label{sec:baselines}
\label{sec:results}

The \CountWord{\NumBaselines} baselines cover audio, visual, and audio-visual inputs, with a pair of models per input. Each baseline trains on hard labels from the full training part once per fold. C3D~\citep{tran2015c3d}, also evaluated on DFEW, MAFW, and FERV39k~\citep{wang2022ferv39k}, trains from scratch with stochastic gradient descent and the DFEW settings. Validation UAR selects the C3D learning rate among \BaseCthreeLrGrid{} rates from \BaseCthreeLrMin{} to \BaseCthreeLrMax{}. MAE-DFER~\citep{sun2023maedfer} uses the authors' implementation and DFEW fine-tuning settings after pretraining by masked reconstruction of faces from VoxCeleb2~\citep{chung2018voxceleb2}.

The audio probes fit multinomial logistic regression to frozen encoder features. For AudioMAE~\citep{huang2022audiomae}, the features concatenate the class token and the mean of the patch tokens from the first \BaseAmaeSeconds{}~s, as in MMA-DFER~\citep{chumachenko2024mmadfer}. For WavLM Base+~\citep{chen2022wavlm}, pretrained on English speech, the features average a single layer over the whole clip. Validation UAR selects the regularization and the WavLM Base+ layer within each fold. The same probe on emotion2vec+~\citep{ma2024emotion2vec}, a speech emotion encoder, falls outside the baseline count because emotion2vec+ also contributes to the labels. MMA-DFER and ABVnet~\citep{yang2026abvnet} use frozen MAE-Face~\citep{ma2023maeface} and AudioMAE encoders for faces and log-mel spectrograms. MMA-DFER trains prompts and a fusion layer within and between the encoders, and ABVnet trains adapters and a cross-modal temporal module. Both use AdamW with the authors' DFEW settings, without tuning on VI-DFER. \Cref{tab:trainsettings} gives the crop sizes, training epochs, and learning rates.

\begin{table}[!htbp]
\centering
\footnotesize
\caption{Training settings for the visual and audio-visual networks. Each network uses \BaseFrames{} frames per clip, and evaluation uses the final epoch.}
\label{tab:trainsettings}
\setlength{\tabcolsep}{4pt}
\begin{tabular}{@{}lrrr@{}}
\toprule
Network & Crop side (px) & Epochs & Learning rate \\
\midrule
C3D & \BaseCthreeImg & \BaseCthreeEpochs & \BaseCthreeLr \\
MAE-DFER & \BaseMaeImg & \BaseMaeEpochs & \BaseMaeLr \\
MMA-DFER & \BaseMmaImg & \BaseEpochs & \BaseMmaLr \\
ABVnet & \BaseAbvImg & \BaseEpochs & \BaseAbvLr \\
\bottomrule
\end{tabular}
\end{table}

\begin{table*}[!t]
  \centering
  \caption{Baseline results (\%). Full and A+B: UAR and WAR against hard labels, mean
  $\pm$ standard deviation over \NumFolds{} folds. Gold test: UAR against human majorities on \NumTestInRelease{} gold test clips pooled over folds. DFEW: published UAR~\citep{jiang2020dfew,sun2023maedfer,chumachenko2024mmadfer,yang2026abvnet}. Dashes: not evaluated. emotion2vec+ also contributes to the labels.}
  \label{tab:baselines}
  \scriptsize
  \setlength{\tabcolsep}{3.5pt}
  \begin{tabular}{@{}lcccccc@{}}
    \toprule
    & \multicolumn{2}{c}{Full test folds} & \multicolumn{2}{c}{A+B test sets} & Gold test & DFEW \\
    \cmidrule(lr){2-3}\cmidrule(lr){4-5}\cmidrule(lr){6-6}\cmidrule(l){7-7}
    Model & UAR & WAR & UAR & WAR & UAR & UAR \\
    \midrule
    \multicolumn{7}{@{}l}{\emph{Audio}} \\
    AudioMAE & \BaseAmaeUar{}\,$\pm$\,\BaseAmaeUarSd & \BaseAmaeWar{}\,$\pm$\,\BaseAmaeWarSd & \BaseAmaeUarAB{}\,$\pm$\,\BaseAmaeUarABSd & \BaseAmaeWarAB{}\,$\pm$\,\BaseAmaeWarABSd & -- & -- \\
    WavLM Base+ & \BaseWavlmUar{}\,$\pm$\,\BaseWavlmUarSd & \BaseWavlmWar{}\,$\pm$\,\BaseWavlmWarSd & \BaseWavlmUarAB{}\,$\pm$\,\BaseWavlmUarABSd & \BaseWavlmWarAB{}\,$\pm$\,\BaseWavlmWarABSd & \GoldWavlmUar & -- \\
    \multicolumn{7}{@{}l}{\emph{Visual}} \\
    C3D & \BaseCthreeUar{}\,$\pm$\,\BaseCthreeUarSd & \BaseCthreeWar{}\,$\pm$\,\BaseCthreeWarSd & \BaseCthreeUarAB{}\,$\pm$\,\BaseCthreeUarABSd & \BaseCthreeWarAB{}\,$\pm$\,\BaseCthreeWarABSd & \GoldCthreeUar & \LitCthreeDfewUar \\
    MAE-DFER & \BaseMaeUar{}\,$\pm$\,\BaseMaeUarSd & \BaseMaeWar{}\,$\pm$\,\BaseMaeWarSd & \BaseMaeUarAB{}\,$\pm$\,\BaseMaeUarABSd & \BaseMaeWarAB{}\,$\pm$\,\BaseMaeWarABSd & \GoldMaeUar & \LitMaeDfewUar \\
    \multicolumn{7}{@{}l}{\emph{Audio-visual}} \\
    MMA-DFER & \BaseMmaUar{}\,$\pm$\,\BaseMmaUarSd & \BaseMmaWar{}\,$\pm$\,\BaseMmaWarSd & \BaseMmaUarAB{}\,$\pm$\,\BaseMmaUarABSd & \BaseMmaWarAB{}\,$\pm$\,\BaseMmaWarABSd & \GoldMmaHardUar & \LitMmaDfewUar \\
    ABVnet & \BaseAbvUar{}\,$\pm$\,\BaseAbvUarSd & \BaseAbvWar{}\,$\pm$\,\BaseAbvWarSd & \BaseAbvUarAB{}\,$\pm$\,\BaseAbvUarABSd & \BaseAbvWarAB{}\,$\pm$\,\BaseAbvWarABSd & \GoldAbvHardUar & \LitAbvDfewUar \\
    \midrule
    emotion2vec+ probe & \BaseEvecUar{}\,$\pm$\,\BaseEvecUarSd & \BaseEvecWar{}\,$\pm$\,\BaseEvecWarSd & \BaseEvecUarAB{}\,$\pm$\,\BaseEvecUarABSd & \BaseEvecWarAB{}\,$\pm$\,\BaseEvecWarABSd & \GoldEvecUar & -- \\
    \bottomrule
  \end{tabular}
\end{table*}

\begin{table*}[!t]
  \centering
  \caption{Recall of each class against hard labels on the full test folds (\%), mean $\pm$ standard deviation over the \NumFolds{} folds.}
  \label{tab:perclass}
  \scriptsize
  \setlength{\tabcolsep}{3.5pt}
  \begin{tabular}{@{}lcccccc@{}}
    \toprule
    & \multicolumn{2}{c}{Audio} & \multicolumn{2}{c}{Visual} & \multicolumn{2}{c}{Audio-visual} \\
    \cmidrule(lr){2-3}\cmidrule(lr){4-5}\cmidrule(l){6-7}
    Class & AudioMAE & WavLM Base+ & C3D & MAE-DFER & MMA-DFER & ABVnet \\
    \midrule
    Happy    & \BaseAmaeRecHappy{}\,$\pm$\,\BaseAmaeRecHappySd & \BaseWavlmRecHappy{}\,$\pm$\,\BaseWavlmRecHappySd & \BaseCthreeRecHappy{}\,$\pm$\,\BaseCthreeRecHappySd & \BaseMaeRecHappy{}\,$\pm$\,\BaseMaeRecHappySd & \BaseMmaRecHappy{}\,$\pm$\,\BaseMmaRecHappySd & \BaseAbvRecHappy{}\,$\pm$\,\BaseAbvRecHappySd \\
    Sad      & \BaseAmaeRecSad{}\,$\pm$\,\BaseAmaeRecSadSd & \BaseWavlmRecSad{}\,$\pm$\,\BaseWavlmRecSadSd & \BaseCthreeRecSad{}\,$\pm$\,\BaseCthreeRecSadSd & \BaseMaeRecSad{}\,$\pm$\,\BaseMaeRecSadSd & \BaseMmaRecSad{}\,$\pm$\,\BaseMmaRecSadSd & \BaseAbvRecSad{}\,$\pm$\,\BaseAbvRecSadSd \\
    Neutral  & \BaseAmaeRecNeutral{}\,$\pm$\,\BaseAmaeRecNeutralSd & \BaseWavlmRecNeutral{}\,$\pm$\,\BaseWavlmRecNeutralSd & \BaseCthreeRecNeutral{}\,$\pm$\,\BaseCthreeRecNeutralSd & \BaseMaeRecNeutral{}\,$\pm$\,\BaseMaeRecNeutralSd & \BaseMmaRecNeutral{}\,$\pm$\,\BaseMmaRecNeutralSd & \BaseAbvRecNeutral{}\,$\pm$\,\BaseAbvRecNeutralSd \\
    Angry    & \BaseAmaeRecAngry{}\,$\pm$\,\BaseAmaeRecAngrySd & \BaseWavlmRecAngry{}\,$\pm$\,\BaseWavlmRecAngrySd & \BaseCthreeRecAngry{}\,$\pm$\,\BaseCthreeRecAngrySd & \BaseMaeRecAngry{}\,$\pm$\,\BaseMaeRecAngrySd & \BaseMmaRecAngry{}\,$\pm$\,\BaseMmaRecAngrySd & \BaseAbvRecAngry{}\,$\pm$\,\BaseAbvRecAngrySd \\
    Surprise & \BaseAmaeRecSurprise{}\,$\pm$\,\BaseAmaeRecSurpriseSd & \BaseWavlmRecSurprise{}\,$\pm$\,\BaseWavlmRecSurpriseSd & \BaseCthreeRecSurprise{}\,$\pm$\,\BaseCthreeRecSurpriseSd & \BaseMaeRecSurprise{}\,$\pm$\,\BaseMaeRecSurpriseSd & \BaseMmaRecSurprise{}\,$\pm$\,\BaseMmaRecSurpriseSd & \BaseAbvRecSurprise{}\,$\pm$\,\BaseAbvRecSurpriseSd \\
    Disgust  & \BaseAmaeRecDisgust{}\,$\pm$\,\BaseAmaeRecDisgustSd & \BaseWavlmRecDisgust{}\,$\pm$\,\BaseWavlmRecDisgustSd & \BaseCthreeRecDisgust{}\,$\pm$\,\BaseCthreeRecDisgustSd & \BaseMaeRecDisgust{}\,$\pm$\,\BaseMaeRecDisgustSd & \BaseMmaRecDisgust{}\,$\pm$\,\BaseMmaRecDisgustSd & \BaseAbvRecDisgust{}\,$\pm$\,\BaseAbvRecDisgustSd \\
    Fear     & \BaseAmaeRecFear{}\,$\pm$\,\BaseAmaeRecFearSd & \BaseWavlmRecFear{}\,$\pm$\,\BaseWavlmRecFearSd & \BaseCthreeRecFear{}\,$\pm$\,\BaseCthreeRecFearSd & \BaseMaeRecFear{}\,$\pm$\,\BaseMaeRecFearSd & \BaseMmaRecFear{}\,$\pm$\,\BaseMmaRecFearSd & \BaseAbvRecFear{}\,$\pm$\,\BaseAbvRecFearSd \\
    \bottomrule
  \end{tabular}
\end{table*}

On full test folds scored against hard labels, mean UAR is lowest for audio probes, higher for visual models, and highest for audio-visual models (\cref{tab:baselines}). Architecture and training also differ across groups. \Cref{sec:rq-audio} compares each audio-visual model with and without audio. C3D, MAE-DFER, MMA-DFER, and ABVnet keep their ascending UAR order from the published DFEW results, and all have lower UAR on VI-DFER. Class distributions and labeling methods differ between the corpora, which limits this comparison.

\begin{figure*}[!t]
  \centering
  \includegraphics[width=0.8\textwidth]{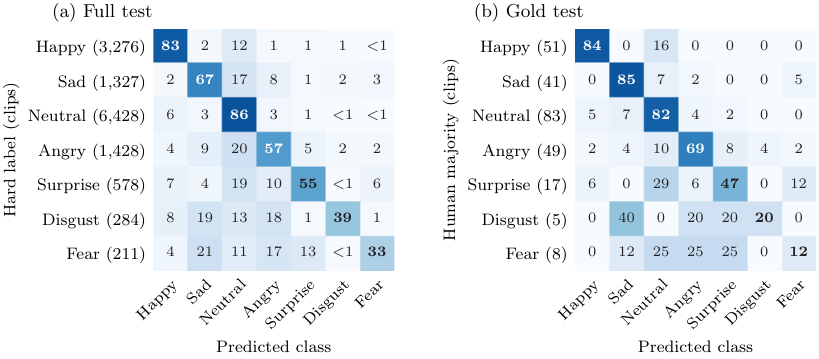}
  \caption{ABVnet predictions (hard-label training, seed \BaseSeed), pooled over \NumFolds{} test folds and shown as row percentages. (a) All clips against hard labels. (b) Gold test clips in VI-DFER with a human majority against that majority. Row labels give clip counts; bold cells give recall.}
  \label{fig:confusion}
\end{figure*}

Every baseline has higher mean UAR on the A+B test sets, which omit tier C and hold few rare-class clips, than on the full test folds. Visual and audio-visual recall is highest for neutral and happy and lowest for fear and disgust (\cref{tab:perclass}). On the full and gold test clips, neutral is the most common wrong prediction of ABVnet for happy, sad, angry, and surprise clips (\cref{fig:confusion}). On the full test folds, sad and angry are the most common wrong predictions for both disgust and fear. ABVnet exceeds MMA-DFER on full-test UAR in \BaseAbvAboveUar{} of \NumFolds{} folds, mainly through surprise, disgust, and fear. Against human majorities on pooled gold test clips, MMA-DFER (\GoldMmaHardUar\%) instead exceeds ABVnet (\GoldAbvHardUar\%).

Pooled over the full test folds, MMA-DFER has lower UAR against hard labels on clips with a likely training face match at \CosSix{} (\cref{sec:identity}). The UAR is \UarMatchLow\% for matched clips and \UarNoMatchLow\% for unmatched clips. Matched clips come mostly from film, television, and talk shows, so differences in source and class mix limit what this comparison shows about identity overlap.

\subsection{Training labels}
\label{sec:rq-labels}
\label{sec:ablations}
Each trained variant of MMA-DFER and ABVnet in \cref{tab:ablation} uses seed \BaseSeed{} once per fold. The variants omit audio, restrict the training clips, or replace hard labels with soft or smoothed labels. The reference rows train with scene audio on hard labels from all training clips. On pooled gold test clips, the negative log-likelihood (NLL) averages the negative log probability of the human majority class. The cross-entropy (CE) uses the human vote shares as the target distribution.

\begin{table*}[!t]
  \centering
  \caption{Variants of the audio-visual baselines (seed \BaseSeed). Full and A+B: UAR (\%) against hard labels, mean $\pm$ standard deviation over folds. $\Delta$: mean full-test UAR change from the reference row (folds below the reference). Gold test: UAR; majority-class NLL and CE against human vote shares (lower is better).}
  \label{tab:ablation}
  \scriptsize
  \setlength{\tabcolsep}{4pt}
  \begin{tabular}{@{}lcr@{\hspace{5pt}}cccc@{}}
    \toprule
    & \multicolumn{2}{c}{Full test folds} & A+B test sets & \multicolumn{3}{c}{Gold test} \\
    \cmidrule(lr){2-3}\cmidrule(lr){4-4}\cmidrule(l){5-7}
    Model & UAR & \multicolumn{1}{c}{$\Delta$} & UAR & UAR & NLL & CE \\
    \midrule
    MMA-DFER & \BaseMmaUar{}\,$\pm$\,\BaseMmaUarSd & \multicolumn{1}{c}{--} & \BaseMmaUarAB{}\,$\pm$\,\BaseMmaUarABSd & \GoldMmaHardUar & \GoldMmaHardNll & \GoldMmaHardCe \\
    \quad trained without audio & \AblVonlyUar{}\,$\pm$\,\AblVonlyUarSd & \AblDiffVonlyUar{} (\AblLowerVonlyUar) & \AblVonlyUarAB{}\,$\pm$\,\AblVonlyUarABSd & \GoldVonlyUar & \GoldVonlyNll & \GoldVonlyCe \\
    \quad audio removed at test & \AblMmaNoaudioUar{}\,$\pm$\,\AblMmaNoaudioUarSd & \AblDiffMmaNoaudioUar{} (\AblLowerMmaNoaudioUar) & \AblMmaNoaudioUarAB{}\,$\pm$\,\AblMmaNoaudioUarABSd & -- & -- & -- \\
    \quad trained on tiers A and B only & \AblAbtrainUar{}\,$\pm$\,\AblAbtrainUarSd & \AblDiffAbtrainUar{} (\AblLowerAbtrainUar) & \AblAbtrainUarAB{}\,$\pm$\,\AblAbtrainUarABSd & \GoldAbtrainUar & \GoldAbtrainNll & \GoldAbtrainCe \\
    \quad size-matched subset & \AblMatchabUar{}\,$\pm$\,\AblMatchabUarSd & \AblDiffMatchabUar{} (\AblLowerMatchabUar) & \AblMatchabUarAB{}\,$\pm$\,\AblMatchabUarABSd & \GoldMatchabUar & \GoldMatchabNll & \GoldMatchabCe \\
    \quad trained on soft labels & \AblMmaSoftUar{}\,$\pm$\,\AblMmaSoftUarSd & \AblDiffMmaSoftUar{} (\AblLowerMmaSoftUar) & \AblMmaSoftUarAB{}\,$\pm$\,\AblMmaSoftUarABSd & \GoldMmaSoftUar & \GoldMmaSoftNll & \GoldMmaSoftCe \\
    \quad label smoothing & \AblMmaLsUar{}\,$\pm$\,\AblMmaLsUarSd & \AblDiffMmaLsUar{} (\AblLowerMmaLsUar) & \AblMmaLsUarAB{}\,$\pm$\,\AblMmaLsUarABSd & \GoldMmaLsUar & \GoldMmaLsNll & \GoldMmaLsCe \\
    \midrule
    ABVnet & \BaseAbvUar{}\,$\pm$\,\BaseAbvUarSd & \multicolumn{1}{c}{--} & \BaseAbvUarAB{}\,$\pm$\,\BaseAbvUarABSd & \GoldAbvHardUar & \GoldAbvHardNll & \GoldAbvHardCe \\
    \quad trained without audio & \AblAbvVonlyUar{}\,$\pm$\,\AblAbvVonlyUarSd & \AblDiffAbvVonlyUar{} (\AblLowerAbvVonlyUar) & \AblAbvVonlyUarAB{}\,$\pm$\,\AblAbvVonlyUarABSd & \GoldAbvVonlyUar & \GoldAbvVonlyNll & \GoldAbvVonlyCe \\
    \quad audio removed at test & \AblAbvNoaudioUar{}\,$\pm$\,\AblAbvNoaudioUarSd & \AblDiffAbvNoaudioUar{} (\AblLowerAbvNoaudioUar) & \AblAbvNoaudioUarAB{}\,$\pm$\,\AblAbvNoaudioUarABSd & -- & -- & -- \\
    \quad trained on tiers A and B only & \AblAbvAbtrainUar{}\,$\pm$\,\AblAbvAbtrainUarSd & \AblDiffAbvAbtrainUar{} (\AblLowerAbvAbtrainUar) & \AblAbvAbtrainUarAB{}\,$\pm$\,\AblAbvAbtrainUarABSd & \GoldAbvAbtrainUar & \GoldAbvAbtrainNll & \GoldAbvAbtrainCe \\
    \quad size-matched subset & \AblAbvMatchabUar{}\,$\pm$\,\AblAbvMatchabUarSd & \AblDiffAbvMatchabUar{} (\AblLowerAbvMatchabUar) & \AblAbvMatchabUarAB{}\,$\pm$\,\AblAbvMatchabUarABSd & \GoldAbvMatchabUar & \GoldAbvMatchabNll & \GoldAbvMatchabCe \\
    \quad trained on soft labels & \AblAbvSoftUar{}\,$\pm$\,\AblAbvSoftUarSd & \AblDiffAbvSoftUar{} (\AblLowerAbvSoftUar) & \AblAbvSoftUarAB{}\,$\pm$\,\AblAbvSoftUarABSd & \GoldAbvSoftUar & \GoldAbvSoftNll & \GoldAbvSoftCe \\
    \quad label smoothing & \AblAbvLsUar{}\,$\pm$\,\AblAbvLsUarSd & \AblDiffAbvLsUar{} (\AblLowerAbvLsUar) & \AblAbvLsUarAB{}\,$\pm$\,\AblAbvLsUarABSd & \GoldAbvLsUar & \GoldAbvLsNll & \GoldAbvLsCe \\
    \bottomrule
  \end{tabular}
\end{table*}

\paragraph{Training on tiers A and B}
Including tier C in training raises full-test UAR for both models despite the noisier labels. Training on tiers A and B alone also lowers UAR on the A+B test sets. A size-matched control samples clips at random from the full training part to match the A+B training count in each class. A+B training exceeds this control on full-test UAR in every fold, by \AblDiffAbtrainMatchabUar{} points on average for MMA-DFER and \AblDiffAbvAbtrainMatchabUar{} for ABVnet. Relative to full training, both subsets change the number of clips and the class mix, so these comparisons cannot isolate the effect of the tier C labels.

\paragraph{Soft labels}
Tier A keeps its human labels throughout. For tiers B and C, the alternatives to hard labels are soft labels and hard labels with label smoothing~\citep{szegedy2016rethinking}. Soft-label training uses the calibrated class distribution of each clip as the target. Smoothing gives the hard class the mean $\hat{p}$ among the tier B and C training clips of the fold and spreads the rest equally over the other classes.

Soft labels raise full-test UAR against hard labels in every fold, by \AblDiffMmaSoftUar{} points on average for MMA-DFER and \AblDiffAbvSoftUar{} for ABVnet, whereas smoothing gives no such gain. Against human majorities on pooled gold test clips, both models instead lose UAR at seed \BaseSeed{}. On these \NumTestInRelease{} clips, the soft minus hard UAR difference for MMA-DFER is \GoldDiffMmaSoftUar{} points against human majorities and \RefMmaMachineDiff{} points against the machine labels that these clips would have without human votes. For ABVnet, the respective differences are \GoldDiffAbvSoftUar{} and \RefAbvMachineDiff{} points. The two references disagree on \NumRefDiffer{} clips, and scoring against machine labels shifts the comparison toward soft-label training.

On pooled gold test clips, soft labels give both models a lower majority-label NLL and a lower CE against human vote shares than hard or smoothed labels. Across \CountWord{\NumSoftSeeds} MMA-DFER seeds, NLL and CE fall at every seed relative to hard labels, with mean changes of \SeedMmaSoftNllMean{} and \SeedMmaSoftCeMean{}. Unlike NLL and CE, the gold UAR difference changes sign across seeds, from \GoldSeedMmaSoftUarMin{} to \GoldSeedMmaSoftUarMax{} points, whereas the mean full-test UAR change is \SeedMmaSoftFoldUarMean{} points.

\subsection{Scene audio}
\label{sec:rq-audio}
Removing audio only at test lowers full-test UAR against hard labels in every fold, by \AblLossMmaNoaudioUar{} points on average for MMA-DFER and \AblLossAbvNoaudioUar{} for ABVnet (\cref{tab:ablation}). Training and testing without audio (\emph{trained without audio}) gives smaller mean losses, \AblLossVonlyUar{} and \AblLossAbvVonlyUar{} points, respectively. Against human majorities on pooled gold test clips, training without audio lowers UAR by \GoldDropVonlyUar{} points for MMA-DFER and \GoldDropAbvVonlyUar{} for ABVnet. On the \NumTestRandomInRelease{} random-stratum clips, the respective losses are \GoldRandomDropVonlyUar{} and \GoldRandomDropAbvVonlyUar{} points. This stratum contains only \NumRandomFear{} fear clips and \NumRandomDisgust{} disgust clips, all disgust clips from a single channel. The fold and gold comparisons differ in both clips and reference labels. Audio removal takes away speech, music, and background sound together, and the speaker can differ from the person shown. These losses therefore measure the contribution of the soundtrack and cannot quantify how much vocal information the hard labels miss.

All audio probes score below C3D on full-test UAR (\cref{tab:baselines}). On pooled gold test clips, the emotion2vec+ probe nearly matches C3D (\GoldEvecUar\% versus \GoldCthreeUar\%), but emotion2vec+ scores guide the selection of the enriched stratum (\cref{sec:gold}). On the random stratum, the UAR difference between the probe and C3D is \GoldRandomDiffEvecCthreeUar{} points.

\subsection{Transfer between corpora}
\label{sec:xcorpus}
MMA-DFER and ABVnet each use the same code and settings across corpora, and the model of each fold scores the corresponding fold of the target corpus (\cref{tab:xcorpus}). MAFW training retains \LitMafwSingle{} outputs. Scoring selects the most probable of the \CountWord{\NumClasses} shared classes and includes only target clips from those classes.

\begin{table*}[!t]
\centering
\footnotesize
\caption{Cross-corpus UAR (\%) against the target corpus labels, mean over \NumFolds{} folds. Rows: training corpus; columns: test corpus. MAFW-\NumClasses: the MAFW clips of the \NumClasses{} shared classes. Diagonal (bold): target-corpus training.}
\label{tab:xcorpus}
\setlength{\tabcolsep}{4pt}
\begin{tabular}{@{}lrrrrrr@{}}
\toprule
& \multicolumn{3}{c}{MMA-DFER} & \multicolumn{3}{c}{ABVnet} \\
\cmidrule(lr){2-4}\cmidrule(l){5-7}
Trained on & DFEW & MAFW-\NumClasses & VI-DFER & DFEW & MAFW-\NumClasses & VI-DFER \\
\midrule
DFEW & \textbf{\XcMmaDfewToDfewUar} & \XcMmaDfewToMafwUar & \XcMmaDfewToVidferUar & \textbf{\XcAbvDfewToDfewUar} & \XcAbvDfewToMafwUar & \XcAbvDfewToVidferUar \\
MAFW & \XcMmaMafwToDfewUar & \textbf{\XcMmaMafwToMafwUar} & \XcMmaMafwToVidferUar & \XcAbvMafwToDfewUar & \textbf{\XcAbvMafwToMafwUar} & \XcAbvMafwToVidferUar \\
VI-DFER & \XcMmaVidferToDfewUar & \XcMmaVidferToMafwUar & \textbf{\XcMmaVidferToVidferUar} & \XcAbvVidferToDfewUar & \XcAbvVidferToMafwUar & \textbf{\XcAbvVidferToVidferUar} \\
\bottomrule
\end{tabular}
\end{table*}

Against each target's corpus labels, transfer into or out of VI-DFER lowers mean UAR relative to target-corpus training for both models. The mean losses are \XcDropIntoVidferMin{} to \XcDropIntoVidferMax{} points into VI-DFER and \XcDropFromVidferMin{} to \XcDropFromVidferMax{} points from VI-DFER to DFEW or MAFW. Between DFEW and MAFW, the losses are smaller, \XcDropDfewMafwMin{} to \XcDropDfewMafwMax{} points.

Both models predict neutral too often on DFEW after VI-DFER training and too seldom on VI-DFER after DFEW training. For example, MMA-DFER trained on VI-DFER predicts neutral for \XcNeutralPredMmaVidferToDfew\% of DFEW clips, whereas the DFEW labels give \XcNeutralTrueDfew\%. On the same \XcGoldN{} VI-DFER gold test clips, DFEW training changes UAR against human majorities by \XcGoldUarDiffMma{} points for MMA-DFER and \XcGoldUarDiffAbv{} points for ABVnet relative to VI-DFER training. The available labels cannot separate domain effects from differences in how the corpora use neutral.

\section{Discussion}
\label{sec:discussion}

\subsection{Practical use}
\label{sec:practical}

\paragraph{Prioritizing human review}
A new language or domain needs a small gold dev set to fit the reliability weights, temperature, and threshold $\tau$. Review machine-labeled clips below $\tau$ in order of increasing $\hat{p}$. The language-model pair has higher gold test accuracy than the soft label but leaves more random-stratum errors after the same number of reviews (\cref{tab:annotators}). Fear, disgust, and surprise need targeted human labels, since most VI-DFER clips of these classes belong to tier C (\cref{tab:stats}).

\paragraph{Choosing training labels}
We recommend training on the full training part of each fold. Both audio-visual baselines achieve higher full-test UAR with tier C than with tiers A and B alone, although dropping tier C changes both the number of clips and the class mix. Report full-test UAR and WAR, A+B UAR, and gold UAR. A+B fear recall is unstable.

Outside tier A, the hard label is the most probable class of the soft label. On pooled gold test clips, scoring against machine labels therefore shifts the UAR comparisons of both models toward soft-label training. Soft labels raise full-test UAR against hard labels, but the UAR change against human majorities varies in sign across MMA-DFER seeds (\cref{sec:rq-labels}). Soft labels suit uses that need class probabilities. Both models then have a lower NLL of the majority class and a lower CE against human votes than with hard or smoothed labels. For MMA-DFER, both losses fall relative to hard labels at every tested seed.

\paragraph{Using scene audio}
Scene audio helps both audio-visual baselines. Training without audio lowers UAR more on gold test clips than on the full test folds, although the two evaluations differ in both clips and reference labels (\cref{sec:rq-audio}). Removing audio only at test gives a larger full-test loss and measures how a trained model responds to missing audio rather than the value of audio for training.

\paragraph{Evaluating transfer}
Transfer comparisons should score models against the target corpus labels and use training on the target corpus as the baseline. For both models, transfer into or out of VI-DFER loses more UAR on the shared classes than transfer between DFEW~\citep{jiang2020dfew} and MAFW~\citep{liu2022mafw} (\cref{tab:xcorpus}). Neutral predictions shift with the training corpus in both directions, and the available labels cannot separate differences in source material from differences in the use of neutral.

\subsection{Limitations}
\label{sec:limitations}

The human reference comes from \CountWord{\NumHumanAnnotators} annotators per clip, with moderate agreement on clips where all of them assigned an emotion (\cref{sec:gold}). Gold dev and test clips share some source videos, and the gold test set, which includes the enriched stratum, serves both to choose and to evaluate the annotator combination. The language models rank neutral first for some gold test clips that people label happy or angry (\cref{sec:neutral}), and their prior exposure to the source footage is unknown. Below $\tau$, machine labels often disagree with human majorities on gold test clips. Tier C clips retain machine labels with review flags and uncertainty measures, but gold error counts measure neither review time nor actual corrections.

Acted film and television scenes predominate, a few channels contribute a large share of clips, and selection favors visible faces and speech. The class shares therefore cannot estimate emotion frequencies in everyday Vietnamese life. The folds separate channels, videos, and programs, but actors and hosts can recur across folds. MMA-DFER has lower UAR against hard labels on clips with a likely training face match, but differences in source and class mix prevent attributing this gap to identity overlap (\cref{sec:results}). Of \ScreenResidualOf{} random-stratum test clips retained by screening, annotators judge \ScreenResidualN{} unusable, and model age estimates can miss some minors (\cref{sec:release}). VI-DFER lacks regional accent, gender, and other speaker annotations for demographic fairness analyses~\citep{li2024bffn}.

The speaker can differ from the person shown, and removing audio removes speech, music, and effects together. The audio-only baselines use frozen encoders pretrained on English speech or general audio. The text descriptions follow EMER~\citep{lian2023emer} in describing emotion cues in words but can repeat transcript errors. Human ratings cover only a gold test sample (\cref{tab:textcheck}), so the descriptions are best used as weak supervision.

Future work can extend human labels to tier C clips, starting with fear, disgust, and surprise, and record review time and the hard labels that reviewers change. Speaker annotations would support fairness analyses across accents and genders.

\section{Conclusion}
\label{sec:conclusion}

VI-DFER contains in-the-wild clips selected for Vietnamese speech, each with a main face track, scene audio, and a transcript. Every clip also has hard and soft labels for the \CountWord{\NumClasses} DFEW classes, a reliability tier, and a text description. We weight model annotators by per-class reliability on gold dev clips and calibrate the combined scores to human vote shares on the same clips. A review threshold on the top calibrated probability then separates accepted machine labels from clips flagged for review. Among random-stratum gold test clips in VI-DFER with a human majority, most accepted machine labels match the majority. The flagged clips contain most of the machine-label errors, more than a random review of the same size would find. We benchmark \CountWord{\NumBaselines} audio, visual, and audio-visual baselines on channel-disjoint folds, where the audio probes on frozen encoders score lowest. Both audio-visual baselines reach higher full-test UAR against hard labels when training also includes the flagged tier C clips than with tiers A and B alone. The choice of reference labels changes the comparison of training labels. Soft-label training raises full-test UAR against hard labels for both audio-visual baselines. Against human majorities on pooled gold test clips, the UAR change varies in sign across the tested MMA-DFER seeds, while NLL and CE fall at every seed. Training without audio lowers the UAR of both audio-visual baselines, less against hard labels on the full test folds than against human majorities on pooled gold test clips. On the shared classes, transfer between VI-DFER and either DFEW or MAFW loses more UAR relative to training on the target corpus than transfer between DFEW and MAFW. VI-DFER supports audio-visual recognition benchmarks for Vietnamese speech and the evaluation of rules that select clips for human review.

\bibliographystyle{elsarticle-num}
\bibliography{refs}

\end{document}